\documentclass[pdflatex,sn-nature]{sn-jnl}

\usepackage{graphicx}
\usepackage{amsmath,amssymb,amsfonts}
\usepackage{textcomp}
\usepackage{booktabs}
\usepackage{longtable}
\usepackage{tabularx}
\usepackage{array}
\usepackage{adjustbox}
\usepackage[table]{xcolor}
\usepackage[section]{placeins}
\usepackage[title]{appendix}
\usepackage[normalem]{ulem}

\begin{document}

\title[STABench]{Benchmarking vision-language models for surgical action anticipation}
\author*[1]{\fnm{Feng} \sur{Chen}}\email{feng.chen@ed.ac.uk}
\author[1]{\fnm{Konstantinos} \sur{Vilouras}}\email{konstantinos.vilouras@ed.ac.uk}
\author[2]{\fnm{Justicia} \sur{Kyeremeh}}\email{jk974@cam.ac.uk}
\author[1]{\fnm{Yuyang} \sur{Xue}}\email{yxue2@ed.ac.uk}
\author[1]{\fnm{Anal{\'i}a} \sur{Cabello Cano}}\email{analia.cabello.cano@ed.ac.uk}
\author[1]{\fnm{Madhav} \sur{Agarwal}}\email{madhav.agarwal@ed.ac.uk}
\author[1]{\fnm{Junyu} \sur{Yan}}\email{junyu.yan@ed.ac.uk}
\author[1]{\fnm{Steven} \sur{McDonagh}}\email{s.mcdonagh@ed.ac.uk}
\author[3]{\fnm{Yonghang} \sur{Jiang}}\email{yonghang.jiang@strath.ac.uk}
\author[4]{\fnm{Danial} \sur{Kahani}}\email{danial.kahani@strath.ac.uk}
\author[4]{\fnm{Patricia} \sur{Connolly}}\email{patricia.connolly@strath.ac.uk}
\author[4]{\fnm{Asimina} \sur{Kazakidi}}\email{asimina.kazakidi@strath.ac.uk}
\author[3]{\fnm{Xichun} \sur{Luo}}\email{xichun.luo@strath.ac.uk}
\author[2]{\fnm{Grant D.} \sur{Stewart}}\email{gds35@cam.ac.uk}
\author[4]{\fnm{Wenmiao} \sur{Shu}}\email{will.shu@strath.ac.uk}
\author[1]{\fnm{Sotirios A.} \sur{Tsaftaris}}\email{s.tsaftaris@ed.ac.uk}

\affil*[1]{\orgdiv{School of Engineering}, \orgname{University of Edinburgh}, \orgaddress{\city{Edinburgh}, \country{UK}}}
\affil[2]{\orgdiv{Department of Surgery}, \orgname{University of Cambridge}, \orgaddress{\city{Cambridge}, \country{UK}}}
\affil[3]{\orgdiv{Centre for Precision Manufacturing, Department of Design, Manufacturing and Engineering Management},
\orgname{University of Strathclyde}, \orgaddress{\city{Glasgow}, \country{UK}}}
\affil[4]{\orgdiv{Department of Biomedical Engineering, Wolfson Centre}, \orgname{University of Strathclyde}, \orgaddress{\city{Glasgow}, \country{UK}}}

\abstract{Vision-language models (VLMs) are increasingly explored for intraoperative assistance, yet whether they can reliably anticipate the next surgical action remains unclear. We introduce STABench, to our knowledge the first benchmark asking VLMs to predict the complete set of concurrent actions in the next surgical segment from preceding video frames and workflow history. It comprises 7,120 examples from laparoscopic cholecystectomy and robot-assisted radical prostatectomy videos, constructed from two public datasets. Across 15 general-purpose and medical VLMs, none clearly outperforms simple rules that use only the workflow history, and many errors involve high-risk clinical actions. Our analysis shows that VLMs rely heavily on workflow history and that poor perception of ongoing actions is a key bottleneck. Task-specific fine-tuning yields the largest performance gains, whereas thinking and in-context learning help little. Reliable action anticipation will require VLMs that perceive surgical video accurately and know how each procedure unfolds.}


\maketitle

\section{Introduction}\label{sec:intro}
During a laparoscopic cholecystectomy, the moments before the cystic duct and artery are clipped and divided are among the most consequential of the operation. Anticipating that the cystic duct is about to be clipped would allow the scrub nurse to prepare the clip applier in advance, and anticipating that it is about to be cut could trigger a warning if no clips have yet been applied. Most surgical video analysis, however, recognises what is already happening, such as the current surgical phase or the actions being performed, which supports workflow documentation and context awareness. Intraoperative assistance also requires an answer to a prospective question, namely \textit{which actions are likely to occur next?}

A natural description of these actions is the surgical action triplet $\langle$instrument, verb, target$\rangle$~\cite{nwoye2022rendezvous,nwoye2023cholectriplet}, which identifies an instrument, the action it performs and the anatomical structure or object on which it acts. An action triplet denotes a single surgical action, for example a clipper clipping the cystic artery. Because several instruments often act at the same time, several action triplets can be performed concurrently, for example a grasper retracting the gallbladder while a hook dissects the cystic duct. The next step of an operation can therefore be represented as a set of concurrent action triplets rather than a single one.

Anticipation in surgical data science has mostly targeted coarser quantities, such as when particular instruments will be used~\cite{rivoir2020rethinking,yuan2022anticipation}, which surgical phase will follow~\cite{boels2024supra} and how long the procedure will last~\cite{twinanda2019rsdnet}. Specialised models that predict future action triplets have appeared recently~\cite{11127325,boels2025daril,sharma2025state}. Because the number of concurrent action triplets changes from one segment to the next, anticipating the next step requires deciding not only which actions will be performed but also how many, yet these models usually score each action triplet class separately without considering this number. Their inputs, outputs and prediction horizon are also fixed by a task-specific architecture, so adapting them to new surgical context or to a new procedure requires redesign and retraining. In addition, these specialised models do not offer an easy way (e.g., through natural language) for clinicians to query or interact with their predictions.

Vision-language models (VLMs) offer a different route. Trained on large collections of images, videos and text, they interpret visual input together with textual instructions and they return structured outputs, such as a list of action triplets of any length. A single model can be applied to a new task or new context (e.g., different workflow history) through prompting or adapted with modest fine-tuning, which matters because dense action triplet annotation is prohibitively expensive across the hundreds of procedures performed clinically. Their language interface also allows clinicians to query predictions and request explanations. Medical VLMs, such as MedGemma, Hulu-Med, MedGRPO and SurgVLM, further adapt general-purpose VLMs to medical images, videos (incl. surgical videos) and text~\cite{sellergren2025medgemma,jiang2025hulumedtransparentgeneralistmodel,su2026medgrpo,zeng2025surgvlmlargevisionlanguagemodel,wang2026surgvidlmmultigrainedsurgicalvideo,li2026surgpub,jin2024surgicalllava,schmidgall2024gpvls}.

Recent studies have developed promising approaches for surgical action anticipation with VLMs as key components. For example, LLM-SAP predicts the next action as a single category from long-term surgical context and short-term visual history~\cite{xu2025surgical}, CSAP-Assist plans the coordinated actions of several instruments through a dialogue between instrument agents~\cite{zhang2025csap}, and another study suggests the next actions from a history of recognised basic surgical actions~\cite{xu2026generalized}. These methods represent the next action as a categorical label or as one action per instrument, rather than as the complete set of concurrent action triplets performed next. Each also embeds a VLM in a purpose-built pipeline and demonstrates a particular system rather than measuring what a VLM can anticipate on its own.

Most surgical VLM benchmarks still focus on evaluating the understanding of actions already observed, such as action triplet recognition~\cite{rau2025systematic,zeng2025surgvlmlargevisionlanguagemodel,cheng2026surgxbench,schmidgall2024gpvls,li2026surgpub}. Few existing benchmarks include anticipation, and those that do likewise ask for a single next action, step or phase~\cite{zeng2026surgsigmaspectrumlargescalemultimodal,su2026medgrpo}. None of these benchmarks compares VLM scores with simple rules derived from the workflow itself. Such rules matter because surgical workflow is regular over short time scales. The next step often repeats or recombines actions that were just performed, so a rule that repeats the most recent step can already score well, and a VLM score is informative only in comparison with such rules.

Four questions remain open. First, can VLMs on their own anticipate the complete set of concurrent action triplets that make up the next surgical step? Second, do they anticipate better than simple rules that use only the recent workflow? Third, when they fail, what limits their anticipation? Fourth, how can their anticipation be improved?

To answer these questions, we introduce STABench, a benchmark for surgical action triplet anticipation (STA) with VLMs (Fig.~\ref{fig:stp}). We repurpose two public datasets built for action triplet recognition and detection, CholecT50~\cite{nwoye2022rendezvous} and ProstaTD v2~\cite{chen2026prostatd}, whose videos of laparoscopic cholecystectomy (LC) and robot-assisted radical prostatectomy (RARP) are annotated frame by frame with the action triplets being performed. The two procedures cover distinct surgical settings. LC is a laparoscopic operation on the upper abdomen whose workflow is highly standardised and whose critical steps, the clipping and division of the cystic duct and artery, are well defined. RARP is a robotic operation in the pelvis with more instruments acting at once, up to five concurrent triplets per frame in the source annotations against three in LC. In each STABench example, a VLM receives the video frames preceding the next surgical segment, the triplet sets of earlier segments (the history segments) and, for LC, the surgical phase, and is asked to predict the complete triplet set of the next segment. To our knowledge, STABench is the first benchmark to evaluate VLMs on anticipating the complete set of concurrent surgical action triplets, and the first to compare them with rule-based predictors that use only the recent workflow.

We evaluate 15 general-purpose and medical VLMs on STABench and compare them with three rule-based predictors. We further analyse the clinical risk of their errors using three high-risk tiers of LC action triplets, how much of their correct predictions comes from the workflow history, and how their performance changes when varying the number of history segments or input frames or when the frames are replaced by text. We also test three strategies for improving a VLM: thinking, in-context learning with four ways of choosing the demonstrations, and parameter-efficient fine-tuning. We find that current VLMs do not yet outperform simple rules, often err on high-risk actions, anticipate mainly by reusing the workflow history and are limited by their perception of the ongoing actions, whereas fine-tuning brings clear gains. STABench provides a benchmark for measuring progress in surgical action anticipation with VLMs, and offers evidence of what VLMs can and cannot yet do before they are used for intraoperative assistance.

\section{Results}\label{sec:results}

\subsection{Overview of STABench}\label{subsec:task}

\begin{figure*}[!htbp]
    \centering
    \includegraphics[width=\linewidth]{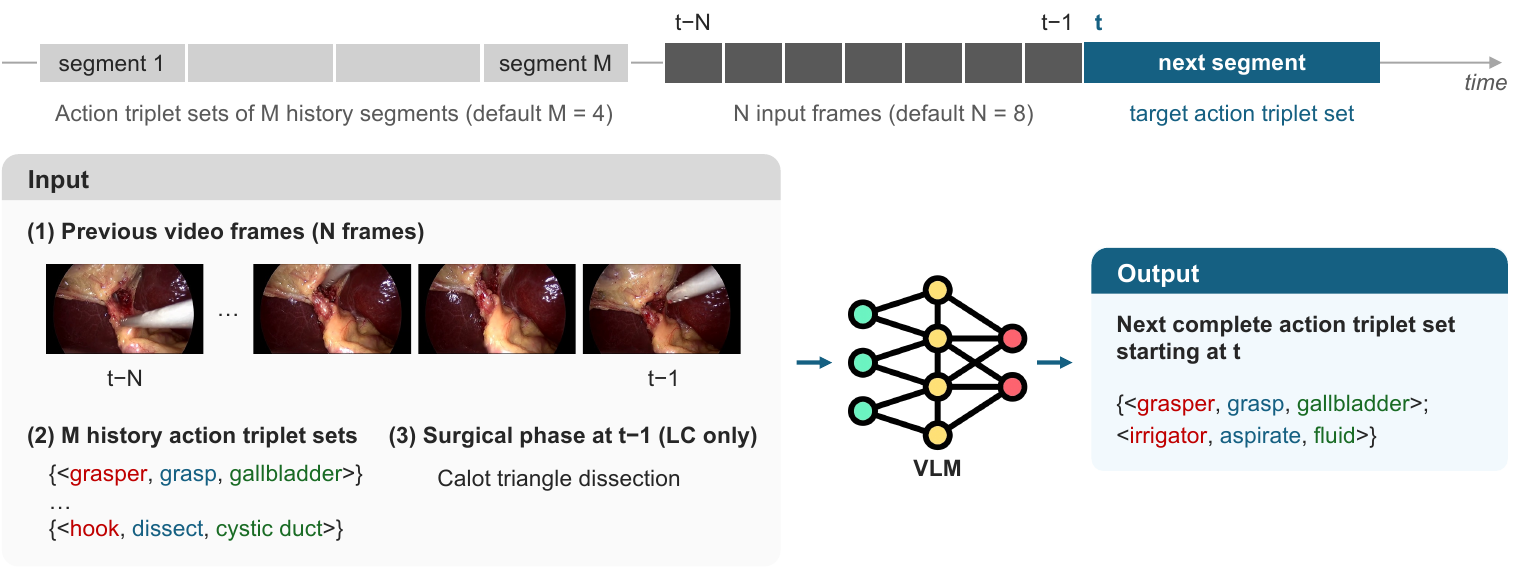}
    \caption{Overview of surgical action triplet anticipation (STA). Top, the timeline of the inputs and the output: the action triplet sets of the $M$ history segments, which end before the first input frame, the $N$ input frames from $t-N$ to $t-1$, and the next segment, which starts at $t$. Bottom, an example of STA. Given the $N$ input frames, the action triplet sets of the $M$ history segments and, for LC, the surgical phase at $t-1$, a VLM predicts the complete set of one or more concurrent $\langle$instrument, verb, target$\rangle$ action triplets of the next segment. By default, $N=8$ and $M=4$. VLM icon made by pojok d from \href{https://www.flaticon.com}{www.flaticon.com}.}
    \label{fig:stp}
\end{figure*}

\noindent \textbf{Task and data.} The objective of STA is to predict the complete set of surgical action triplets performed in the next surgical segment, which starts at time $t$ (Fig.~\ref{fig:stp}). Here a surgical segment refers to a period of consecutive frames in which the same set of action triplets is performed. Each STABench example therefore consists of a short video clip of the $N$ frames from $t-N$ to $t-1$ (by default $N=8$), the action triplet sets of the $M$ most recent completed segments that end before the first input frame (the history segments; by default $M=4$), for LC the phase at the latest frame $t-1$, which RARP's source data do not provide, and the ground-truth action triplet set of the next segment. The VLM returns its prediction as a JSON list of action triplets drawn from a fixed vocabulary of instruments, verbs and targets (Supplementary Table~S1), which is provided in the system prompt. This setup approximates the inputs available to a plausible intraoperative AI assistant, in which the history segments serve as a compact long-term memory of the surgical workflow and the input frames show the ongoing actions.

STABench contains 7,120 examples: 4,193 LC examples constructed from the 50 annotated videos of CholecT50 and 2,927 RARP examples constructed from the 21 annotated videos of ProstaTD v2. Most target segments in STABench contain more than one action triplet, 55.3\% on LC and 91.3\% on RARP, with an average of 1.63 and 2.54 and a maximum of three and five (Supplementary Table~S2), which we set as the maximum length of the model's predicted list. The frequency of every action triplet in the target segments is presented in Supplementary Table~S3, and details of task definition and data construction in Methods Sections~\ref{subsec:methods-definition} and~\ref{subsec:methods-construction}.

\noindent \textbf{VLMs.} 
We evaluated five closed-source general-purpose VLMs (Gemini 3.5 Flash~\cite{google2026gemini35flash}, Gemini 3.6 Flash~\cite{google2026gemini36flash}, Claude Sonnet 5~\cite{anthropic2026claudesonnet5}, GPT-5.6 Luna and GPT-5.6 Terra~\cite{openai2026gpt56}), six open-source general-purpose VLMs (Qwen3.5-4B, -9B and -27B~\cite{qwen3.5}, InternVL3.5-8B-Instruct~\cite{wang2025internvl35advancingopensourcemultimodal}, Molmo2-O-7B~\cite{Clark_2026_CVPR} and Qwen2.5-VL-7B-Instruct~\cite{bai2025qwen25vl}), and four open-source medical VLMs (Hulu-Med-Flash-Preview-27B~\cite{jiang2025hulumedtransparentgeneralistmodel}, MedGemma-27B-Instruct~\cite{sellergren2025medgemma}, MedGRPO-7B~\cite{su2026medgrpo} and Qwen2.5-VL-7B-Surg-CholecT50~\cite{nvidia2025surgcholect50}). The medical VLMs test whether medical training helps; the reported training sources of three of them include datasets used to construct STABench (Methods Section~\ref{subsec:methods-medical-vlms}).

Unless otherwise stated, all VLMs were evaluated zero-shot (i.e., without demonstrations in the prompt) and with thinking off. Inference settings of the evaluated VLMs are provided in Methods Section~\ref{subsec:setting}.

\noindent \textbf{Rule-based predictors.}
We also report three rule-based predictors that do not use a VLM as references (details in Methods Section~\ref{subsec:methods-baselines}):
\begin{enumerate}
    \item Random: it randomly samples up to three (LC) or five (RARP) plausible action triplets, indicating the performance achievable by chance.
    \item CopyLast: it repeats the action triplet set of the most recent history segment. It is correct only when the operation resumes the actions performed just before the input frames, and indicates the performance achievable by simply following the recent workflow.
    \item History-frequency: it predicts the action triplet set starting from time $t$ that most often follows the most recent history segment, and thus indicates what a simple lookup of the annotated workflow achieves.
\end{enumerate}

\noindent \textbf{Primary metrics.} We evaluate the predictions of the VLMs and the rule-based predictors at two primary levels. At the set level, exact set accuracy (ExactAcc) is the proportion of examples in which the predicted action triplet set matches the ground truth exactly, with no missing or additional action triplets, and the any-hit rate (AnyHit) is the proportion in which at least one predicted action triplet is correct. At the action triplet level, an action triplet is counted as correct only when its instrument, verb and target all match, and the micro-averaged F1 score (MicroF1) pools true positives, false positives and false negatives across all examples. We additionally report component-level F1 scores, which score instruments, verbs and targets separately. Details and definitions of metrics are provided in Methods Section~\ref{subsec:methods-metrics}.

\subsection{Overall performance of VLMs}\label{subsec:main}

\begin{figure*}[!htbp]
    \centering
    \includegraphics[width=\linewidth]{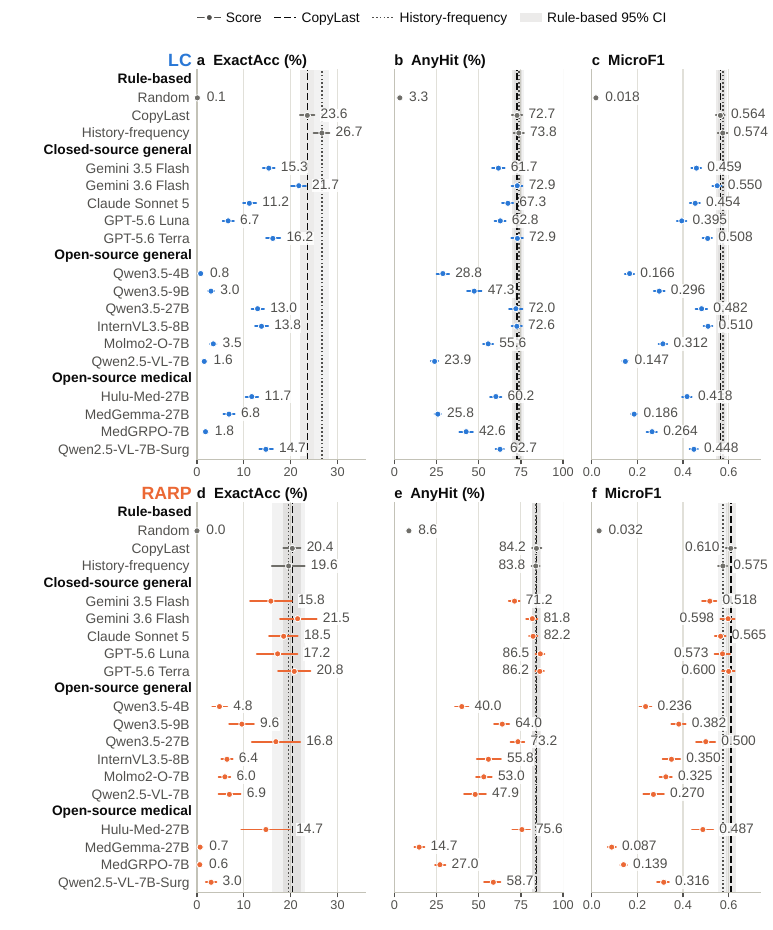}
    \caption{Anticipation performance of the rule-based predictors and the VLMs on LC (\textbf{a}--\textbf{c}) and RARP (\textbf{d}--\textbf{f}). \textbf{a},~\textbf{d}, ExactAcc; \textbf{b},~\textbf{e}, AnyHit; \textbf{c},~\textbf{f}, MicroF1. Dots show each predictor's score and bars its 95\% confidence interval. The dashed line marks CopyLast and the dotted line history-frequency, with their confidence intervals shaded. Random is the mean of five runs, and its confidence intervals are too narrow to be visible. Exact values are given in Supplementary Table~S4, component F1 scores in Supplementary Table~S5 and paired comparisons with the rule-based predictors in Supplementary Tables~S6--S8.}
    \label{fig:main-results}
\end{figure*}

Fig.~\ref{fig:main-results} shows the performance of the rule-based predictors and the VLMs in the default setting. Exact prediction of the next action triplet set is rare. The VLM with the highest ExactAcc, Gemini 3.6 Flash, predicts the exact set in 21.7\% of LC and 21.5\% of RARP examples, although at least one of its predicted action triplets is correct in 72.9\% and 81.8\% of examples (AnyHit), and AnyHit is far higher than ExactAcc for every VLM. Every VLM also scores higher on instruments, verbs and targets separately than on whole action triplets, with targets the most difficult component for every VLM on LC and verbs for most VLMs on RARP (Supplementary Table~S5). The VLMs can therefore anticipate some of the next action triplets but rarely the complete set.

The rule-based predictors place these scores in context. Random reaches a MicroF1 of only 0.018 on LC and 0.032 on RARP and almost never predicts the exact set, showing that the task is not trivial. Repeating the recent workflow, by contrast, is a strong rule. CopyLast reaches a MicroF1 of 0.564 on LC and 0.610 on RARP and predicts the exact set in 23.6\% and 20.4\% of examples. History-frequency reaches a similar MicroF1 on LC (0.574) and a lower one on RARP (0.575), and predicts the exact set more often than CopyLast on LC. None of the 15 VLMs reaches the MicroF1 of CopyLast on either procedure. The closest, Gemini 3.6 Flash on both procedures and GPT-5.6 Terra on RARP, remain slightly below it, by margins within the uncertainty of the estimates, whereas every other VLM is clearly below. Every VLM is also clearly below history-frequency on LC. On RARP, where history-frequency is itself below CopyLast, Gemini 3.6 Flash and GPT-5.6 Terra exceed it and Claude Sonnet 5 and GPT-5.6 Luna match it. ExactAcc leads to a similar conclusion, as no VLM predicts the exact set clearly more often than either rule-based predictor.

On average, the closed-source VLMs outperform the open-source VLMs on both procedures. Within the Qwen3.5 family, MicroF1 increases with model size on both procedures, although even the largest VLM (27B) remains below both rule-based predictors. Medical training does not close the gap, even when the training data overlap with STABench, as observed from the performance of the open-source medical VLMs.

\subsection{VLM errors involve high-risk surgical actions}\label{subsec:risk}

\begin{table*}[!htbp]
\centering
\caption{Clinical risk tiers of the LC triplets. Triplets gives the number of action triplet classes in each tier, and Share the proportion of the 6{,}829 triplets in the LC target segments. The complete list of tiered triplets is provided in Supplementary Table~S9.}
\label{tab:risk-tiers}
\small
\setlength{\tabcolsep}{4pt}
\renewcommand{\arraystretch}{1.15}
\begin{tabularx}{\textwidth}{@{}l>{\raggedright\arraybackslash}X>{\raggedright\arraybackslash}Xrr@{}}
\toprule
\textbf{Tier} & \textbf{Definition} & \textbf{Most frequent triplets in the targets} & \textbf{Triplets} & \textbf{Share} \\
\midrule
A & Irreversible actions on critical structures & $\langle$clipper, clip, cystic duct$\rangle$, $\langle$clipper, clip, cystic artery$\rangle$, $\langle$scissors, cut, cystic duct$\rangle$ & 12 & 4.9\% \\
B & Dissection or energy close to critical structures & $\langle$hook, dissect, cystic duct$\rangle$, $\langle$bipolar, coagulate, liver$\rangle$, $\langle$hook, dissect, cystic artery$\rangle$ & 13 & 9.8\% \\
C & Cutting or energy on non-target tissue & $\langle$hook, dissect, peritoneum$\rangle$, $\langle$bipolar, coagulate, omentum$\rangle$, $\langle$hook, cut, peritoneum$\rangle$ & 6 & 1.0\% \\
Low risk & All other triplets & $\langle$grasper, retract, gallbladder$\rangle$, $\langle$hook, dissect, gallbladder$\rangle$, $\langle$grasper, retract, liver$\rangle$ & 59 & 84.3\% \\
\bottomrule
\end{tabularx}
\end{table*}

\begin{figure*}[!htbp]
    \centering
    \includegraphics[width=\linewidth]{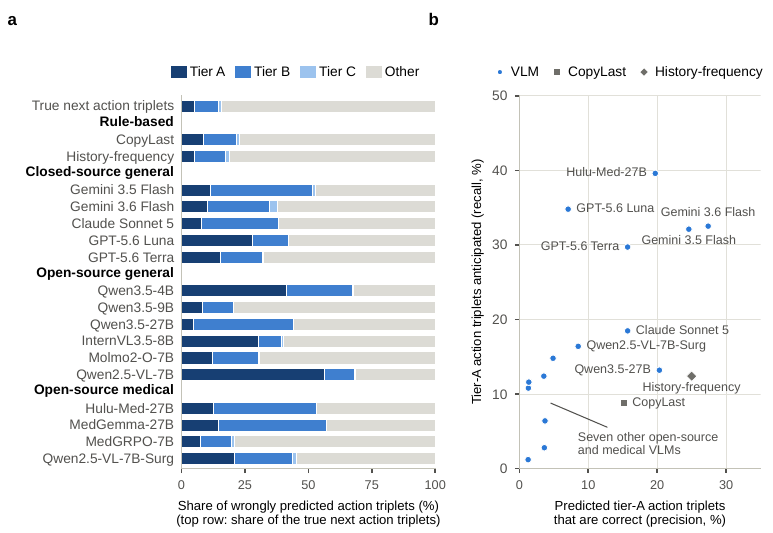}
    \caption{Clinical risk of the predictions on LC, using the risk tiers of Table~\ref{tab:risk-tiers}. \textbf{a}, Share of the wrongly predicted action triplets of each predictor, that is, predicted action triplets that do not occur in the next segment, in each risk tier. The top row gives the share of the true next action triplets in each tier as reference. \textbf{b}, Anticipation of tier-A action triplets. Recall (y-axis) is the share of the 250 tier-A action triplets that begin in the next segment that a predictor anticipates, and precision (x-axis) is the share of its predicted tier-A action triplets that occur in the next segment. The square marks CopyLast and the diamond history-frequency. Qwen3.5-4B, Qwen3.5-9B, InternVL3.5-8B, Molmo2-O-7B, Qwen2.5-VL-7B, MedGemma-27B and MedGRPO-7B are not labelled individually. Values are given in Supplementary Tables~S10 and~S11.}
    \label{fig:risk}
\end{figure*}

Errors in action anticipation differ in their clinical consequences. Predicting that a grasper will grasp rather than retract the gallbladder has little consequence, whereas predicting that the cystic duct is about to be cut when the next segment in fact consists of retracting or dissecting the gallbladder could lead to preparing the wrong instrument or to issuing a misleading warning at a critical point of the operation.

To quantify how many of the VLMs' errors involve high-risk actions, we grouped the LC action triplets into three high-risk tiers (A, B and C) and all other action triplets (Table~\ref{tab:risk-tiers}). Of the 6,829 true action triplets in the next segments of all LC examples, 4.9\%, 9.8\% and 1.0\% belong to tiers A, B and C. The tier assignments were reviewed by a medical doctor with eight years of clinical experience, including general surgical training and four years in colorectal surgery and urology. This analysis was restricted to LC because its data include annotated surgical phases, which allowed the reviewer to determine risk tiers with relatively high confidence.

A large share of the VLMs' errors involves high-risk actions (Fig.~\ref{fig:risk}a). Tier-A and tier-B action triplets make up a larger share of the wrong predictions of CopyLast than of the true next action triplets, and for 13 of the 15 VLMs their share is even larger, the exceptions being Qwen3.5-9B and MedGRPO-7B. In contrast, history-frequency predicts high-risk action triplets wrongly less often than CopyLast. When a VLM's prediction is wrong, it therefore more often concerns a high-risk action (tiers A and B) than when a rule-based predictor's is. For intraoperative assistance, such errors could prompt the surgical team to prepare the wrong instrument or mislead the surgeon to perform an irreversible step before the critical structures have been safely identified.

The same tendency has a positive side when a critical action is about to begin (Fig.~\ref{fig:risk}b). We counted the 250 tier-A action triplets that begin in the next segment (i.e., those that are not yet performed in the final input frame). CopyLast anticipates 8.8\% of them and history-frequency 12.4\%, whereas Gemini 3.5 Flash, Gemini 3.6 Flash, GPT-5.6 Luna and GPT-5.6 Terra anticipate about a third of them and Hulu-Med-27B 39.6\% (y-axis, recall). Their predictions therefore contain information about upcoming critical steps that the history segments alone do not provide. However, at most 27.4\% of the tier-A action triplets predicted by any VLM occur, reached by Gemini 3.6 Flash, the only VLM more precise than history-frequency (x-axis, precision). This shows that current VLMs would raise more false warnings than correct ones for irreversible actions. In practice, such warnings would burden the surgical team at critical moments of the operation and make true warnings hard to tell from false ones.

\subsection{VLMs rely heavily on history segments} \label{subsec:types}

\begin{figure*}[!htbp]
    \centering
    \includegraphics[width=\linewidth]{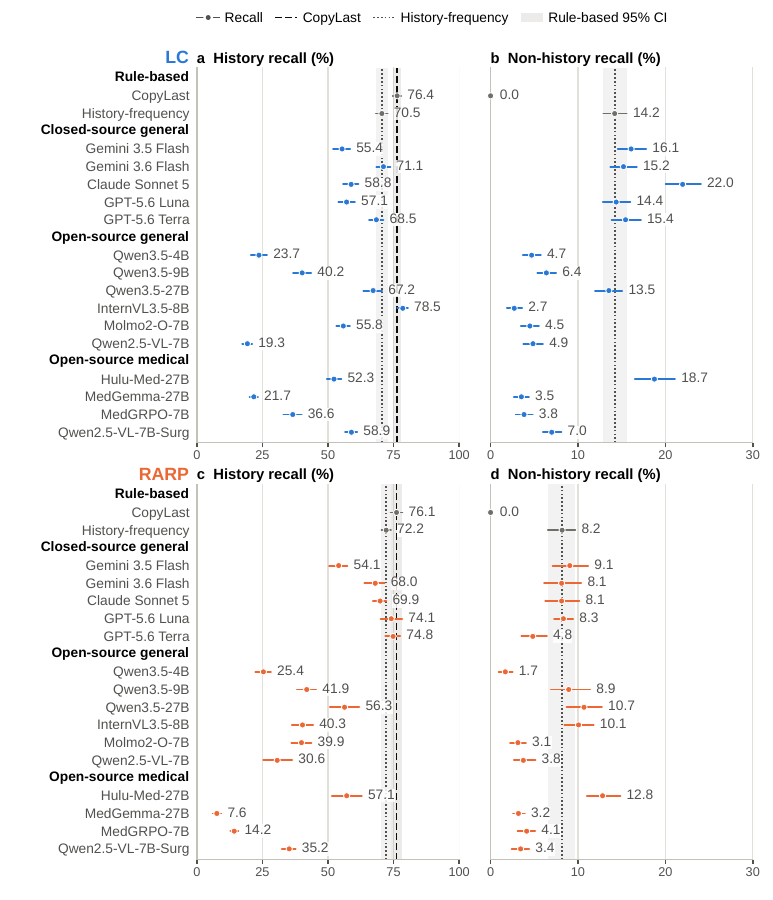}
    \caption{History recall and non-history recall of the rule-based predictors and the VLMs on LC (\textbf{a},~\textbf{b}) and RARP (\textbf{c},~\textbf{d}). \textbf{a},~\textbf{c}, History recall, the share of the true next action triplets that appear in the four history segments that each predictor recovers. These action triplets make up 71\% of the true next action triplets on LC and 78\% on RARP. \textbf{b},~\textbf{d}, Non-history recall, the share of the remaining true next action triplets, which are visible only in the input frames or are new, that each predictor recovers. Dots show each predictor's recall and bars its 95\% confidence interval. The dashed line marks CopyLast and the dotted line history-frequency, with their confidence intervals shaded. CopyLast only repeats the latest workflow history, so its non-history recall is zero. Exact values are given in Supplementary Table~S12.}
    \label{fig:reliance}
\end{figure*}

To understand how the VLMs arrive at their predictions, we separated the true next action triplets by whether they already appear in the four input history segments. Most of them do, 71\% on LC and 78\% on RARP. The remaining action triplets mark a change in the workflow, such as the start of clipping, and are either visible only in the input frames or completely new. We then measured how many of each kind a VLM predicts (Fig.~\ref{fig:reliance}). History recall is the share of the repeated action triplets (i.e., those that appear in the history segments) that a VLM predicts, and non-history recall is the share of the remaining action triplets that it predicts.

The VLMs predict the two kinds of action triplets differently. The strongest closed-source VLMs recover the repeated action triplets about as well as CopyLast and history-frequency, whereas most open-source VLMs recover far fewer (Fig.~\ref{fig:reliance}a,c). The exception is InternVL3.5-8B on LC, which recovers more of them than any other predictor (78.5\%) but fewer of the remaining action triplets than any other VLM (2.7\%, Fig.~\ref{fig:reliance}b). Every VLM recovers only a small share of the action triplets that are not in the history segments, at most 22.0\% on LC (Claude Sonnet 5) and 12.8\% on RARP (Hulu-Med-27B), although several VLMs exceed history-frequency (Fig.~\ref{fig:reliance}b,d). Most of the correct action anticipations of the VLMs therefore repeat the recent workflow.

\begin{figure*}[!htbp]
    \centering
    \includegraphics[width=\linewidth]{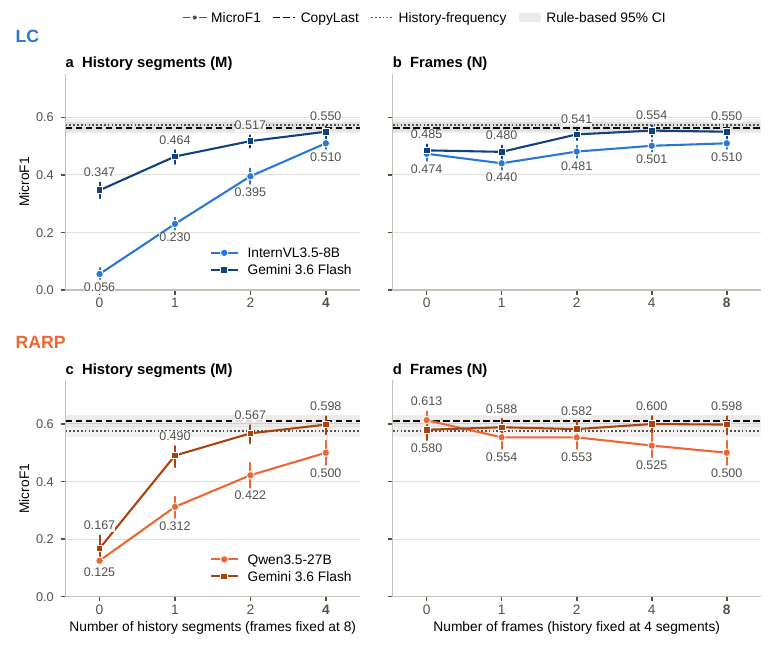}
    \caption{Contribution of the workflow history and the video frames for the strongest open-source VLM on each procedure (InternVL3.5-8B on LC, Qwen3.5-27B on RARP) and for Gemini 3.6 Flash, on LC (\textbf{a},~\textbf{b}) and RARP (\textbf{c},~\textbf{d}). \textbf{a},~\textbf{c}, MicroF1 as the number of history segments $M$ varies, with eight frames. \textbf{b},~\textbf{d}, MicroF1 as the number of frames $N$ varies, with four history segments. The phase at $t-1$ is given on LC in every condition. Dots show MicroF1 and bars its 95\% confidence interval. The dashed line marks CopyLast and the dotted line history-frequency, with their confidence intervals shaded. Values, including ExactAcc and AnyHit, as well as the phase ablation are provided in Supplementary Table~S13.}
    \label{fig:history}
\end{figure*}

To further investigate whether the VLMs rely on the history segments, the input frames or the phase, we varied one input at a time while keeping the others at their default values. We did so for the strongest open-source VLM on each procedure (InternVL3.5-8B on LC and Qwen3.5-27B on RARP) and for Gemini 3.6 Flash, the strongest VLM across the two procedures, on both procedures.

As shown in Fig.~\ref{fig:history}a,c, the history segments are the most important input for all three VLMs. Without any history segment ($M=0$), MicroF1 drops from 0.510 to 0.056 for InternVL3.5-8B and from 0.550 to 0.347 for Gemini 3.6 Flash on LC, and from 0.500 to 0.125 for Qwen3.5-27B and from 0.598 to 0.167 for Gemini 3.6 Flash on RARP, and each additional segment improves the prediction. The input frames matter much less (Fig.~\ref{fig:history}b,d). Removing all eight frames ($N=0$) lowers MicroF1 from 0.510 to 0.474 for InternVL3.5-8B and from 0.550 to 0.485 for Gemini 3.6 Flash on LC and from 0.598 to 0.580 for Gemini 3.6 Flash on RARP, and it raises Qwen3.5-27B on RARP from 0.500 to 0.613, to the level of CopyLast and above history-frequency. The number of frames also affects the VLMs differently. On LC, both VLMs benefit from more frames, although a single frame is no better than none. Qwen3.5-27B on RARP performs best without any frames and, among the settings with frames, best with one or two frames (0.554 and 0.553) and worst with eight, whereas Gemini 3.6 Flash on RARP changes little with the number of frames. Without the phase at the latest video frame, the MicroF1 of InternVL3.5-8B on LC falls from 0.510 to 0.496, whereas Gemini 3.6 Flash does not need it (0.561 without against 0.550 with). ExactAcc and AnyHit show the same effects (Supplementary Table~S13). The history segments are therefore the main source of the VLMs' predictions, whereas the input frames add little and can even lower performance.

\subsection{Video perception is a bottleneck}\label{subsec:perception}

\begin{figure*}[!htbp]
    \centering
    \includegraphics[width=\linewidth]{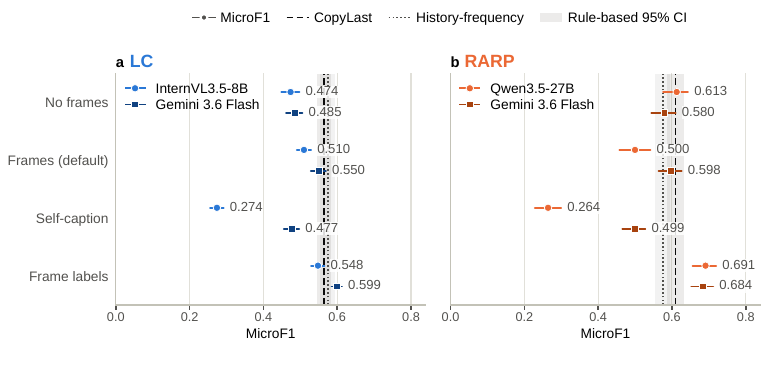}
    \caption{Action triplet anticipation varying the way of input frames provided, for the strongest open-source VLM on each procedure (InternVL3.5-8B on LC, Qwen3.5-27B on RARP) and for Gemini 3.6 Flash, on LC (\textbf{a}) and RARP (\textbf{b}). The frames are removed (no frames), given as images (default eight frames), replaced by the VLM's own caption of them (self-caption) or replaced by their true action triplets written as text (frame labels). Action triplets of four history segments and, on LC, the phase are given. Dots show MicroF1 and bars its 95\% confidence interval. The dashed line marks CopyLast and the dotted line history-frequency, with their confidence intervals shaded. Exact values, ExactAcc and AnyHit are given in Supplementary Table~S14.}
    \label{fig:perception}
\end{figure*}

The limited benefit of the input frames could have two causes. The VLMs may fail to perceive the ongoing actions in the frames, or they may perceive them but fail to use them to anticipate what happens next. To separate the two, we replaced the frames with a textual description of them, keeping the rest of the input unchanged (i.e., the triplet sets of the preceding four segments and the phase for LC), for the same three VLMs as above (InternVL3.5-8B on LC, Qwen3.5-27B on RARP and Gemini 3.6 Flash on both).

In the self-caption condition, each VLM first described the eight frames in its own words and then anticipated the next action triplets from this description. This condition tests whether a VLM can anticipate from its own perception (in text) of the ongoing actions. In the frame-labels condition, the frames were replaced by their true action triplets (from the source data) written as text. This condition tests whether a VLM can anticipate once the ongoing actions are correctly perceived.

A VLM's own description of the input frames is a poor substitute for them (Fig.~\ref{fig:perception}). With self-captions, all four VLM and procedure combinations score below their default input (i.e., with eight video frames), the two open-source VLMs score far below anticipation without any frames and Gemini 3.6 Flash is not better. In contrast, every VLM improves when the ongoing actions are described correctly. With the frame labels, MicroF1 rises from 0.510 to 0.548 for InternVL3.5-8B and from 0.550 to 0.599 for Gemini 3.6 Flash on LC, and from 0.500 to 0.691 for Qwen3.5-27B and from 0.598 to 0.684 for Gemini 3.6 Flash on RARP. Gemini 3.6 Flash on both procedures and Qwen3.5-27B on RARP also exceed both CopyLast and history-frequency, whereas InternVL3.5-8B on LC stays just below them. ExactAcc and AnyHit show the same pattern against the default input (Supplementary Table~S14). Thus, video perception is a clear bottleneck, and once the ongoing actions are known, the VLMs anticipate the next actions more reliably.

\subsection{Different strategies for improving VLMs}\label{subsec:reasoning}

\begin{figure*}[!htbp]
    \centering
    \includegraphics[width=\linewidth]{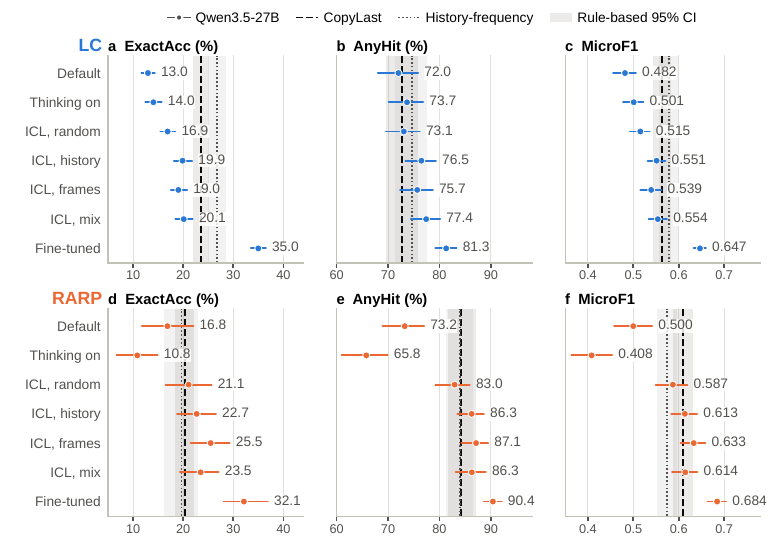}
    \caption{Strategies for improving Qwen3.5-27B on LC (\textbf{a}--\textbf{c}) and RARP (\textbf{d}--\textbf{f}). \textbf{a},~\textbf{d}, ExactAcc; \textbf{b},~\textbf{e}, AnyHit; \textbf{c},~\textbf{f}, MicroF1. Default is with no demonstrations or fine-tuning and thinking off. Thinking on uses the model's thinking mode. ICL (in-context learning) adds three demonstrations from the training folds, chosen at random or retrieved by the similarity of the history segments (history), of the frames (frames) or of both (mix). Fine-tuned uses a LoRA adapter trained on the training folds. Dots show each score and bars its 95\% confidence interval. The dashed line marks CopyLast and the dotted line history-frequency, with their confidence intervals shaded. Exact values are given in Supplementary Table~S15.}
    \label{fig:improvement}
\end{figure*}

The previous sections evaluated the VLMs in the plain setting, without thinking, without demonstrations in the prompt and without any training on STABench. Here we ask what can improve the VLMs.

We used Qwen3.5-27B, the largest open-source general-purpose VLM, which is also the strongest open-source VLM on RARP and the second strongest on LC (Fig.~\ref{fig:main-results}), and applied three strategies separately. With thinking on, the VLM reasons in text before it answers. With in-context learning (ICL), three solved examples (the demonstrations) are placed in the prompt before the test example, each with its correct answer. The demonstrations are either chosen at random or retrieved as the examples most similar to the test example in their history segments (history), their input frames (frames) or both (mix). With fine-tuning, the VLM is trained on the STA task with low-rank adapters (LoRA) on its language model, while the vision encoder and its connector stay frozen.

ICL and fine-tuning use five-fold cross-validation, so each example is predicted using only examples from the other four folds, and history-frequency in this section is fitted on the same folds. Details are provided in Methods Section~\ref{subsec:methods-training}.

Thinking does not reliably help. For Qwen3.5-27B, it raises MicroF1 slightly on LC (from 0.482 to 0.501) and lowers it on RARP (from 0.500 to 0.408; Fig.~\ref{fig:improvement}c,f).
We also ran four of the closed-source VLMs (Gemini 3.5 Flash, Gemini 3.6 Flash, GPT-5.6 Luna and GPT-5.6 Terra) with their providers' default thinking effort (Supplementary Table~S16). Gemini 3.5 Flash and Gemini 3.6 Flash improve on both procedures, whereas the two GPT-5.6 VLMs improve on LC only. Gemini 3.6 Flash is then the only one of these VLMs that exceeds CopyLast, on LC (0.600 against 0.564), and it matches CopyLast on RARP (0.626 against 0.610).

ICL helps more. Every way of choosing the demonstrations raises MicroF1 above the default on both procedures (Fig.~\ref{fig:improvement}c,f). Retrieved demonstrations help more than random ones. On LC, history and mix demonstrations help most (0.551 and 0.554, against 0.515 with random demonstrations). On RARP, frames demonstrations help most (0.633, against 0.587 with random demonstrations).
ICL nevertheless brings the VLM only to about the level of the rule-based predictors. On LC every way of choosing the demonstrations stays below both rule-based predictors (at most 0.554 with mix demonstrations, against 0.564 for CopyLast and 0.578 for history-frequency), and on RARP the frames demonstrations slightly outperform CopyLast (0.633 vs 0.610).

Fine-tuning gives the largest gain (Fig.~\ref{fig:improvement}). The fine-tuned VLM reaches a MicroF1 of 0.647 on LC and 0.684 on RARP and exceeds both rule-based predictors on both procedures in all three metrics, predicting the exact set in 35.0\% and 32.1\% of examples, against 23.6\% and 20.4\% for CopyLast. Unlike the other strategies, fine-tuning trains the VLM on the anticipation task itself, with the same input and output format as at test time, so it can learn from annotated examples how each procedure continues from the history segments and the input frames.

Taken together, the results in this section suggest that what the VLMs lack is less general reasoning ability than procedure-specific knowledge, of how to interpret the surgical scene and of how each procedure continues, which a few demonstrations convey only partly and supervised fine-tuning supplies more comprehensively.

\section{Discussion}\label{sec:discussion}
STABench tests whether VLMs can anticipate the next surgical actions, represented as a set of concurrent action triplets, from video frames and the preceding surgical workflow. Across 15 VLMs and two procedures, current VLMs often predict some of the triplets but rarely the complete set. In the zero-shot setting without thinking, none outperforms both rule-based predictors (Fig.~\ref{fig:main-results}). Their errors also often involve clinically high-risk actions, although some VLMs anticipate upcoming critical actions correctly more often than the rule-based predictors (Fig.~\ref{fig:risk}).

Our analyses of how the VLMs use their inputs, and of strategies for improving them, point to three limitations of VLMs for the STA task. First, the VLMs anticipate mainly by reusing the workflow history. Most of their correct predictions repeat action triplets from the history segments, and they recover only a small share of the next action triplets that are from the video frames or new (Fig.~\ref{fig:reliance}). Removing the history segments lowers performance far more than removing the input frames (Fig.~\ref{fig:history}). Second, the VLMs do not extract the ongoing actions reliably from the video. Anticipating from their own textual description of the input frames is worse than from the frames themselves, whereas a correct description of the same frames improves every VLM tested (Fig.~\ref{fig:perception}). Third, the VLMs lack knowledge of how each surgical procedure unfolds. Fine-tuning effectively reduces this knowledge gap, whereas the gains from thinking and ICL are inconsistent or limited (Fig.~\ref{fig:improvement}).

These findings point to several directions for developing and evaluating VLMs for STA. First, the ongoing actions need to be grounded in the video, for example by adapting the vision encoder to surgical video or by having a VLM reason over the output of a dedicated recognition model. A recent study combined such a recognition model with a VLM for single basic surgical actions~\cite{xu2026generalized}; for STA, the recognition model would also need to identify the set of concurrent action triplets. Second, VLMs need knowledge of how each procedure usually unfolds, which could come from training on the anticipation task with larger annotated datasets covering more procedures and institutions. Training and evaluation should also emphasise the moments when the workflow changes, so that a VLM cannot score well simply by copying the recent history. Third, anticipation is required to be fast enough for live surgery in practice. VLMs take time to respond, especially when they think before answering, whereas the next action can begin within seconds, so smaller or distilled VLMs and methods that process the video as it streams will be needed. Fourth, anticipation benchmarks should report rule-based predictors such as CopyLast and history-frequency as reference, so that a VLM's score can be judged against what simple rules that use only the workflow history achieve. Finally, VLMs for STA should also be evaluated considering their clinical risks. Their errors currently often involve clinically high-risk actions (Fig.~\ref{fig:risk}), and in surgery a missed or wrongly anticipated critical step costs far more than an error on a routine one.

Only once VLMs anticipate surgical actions accurately, quickly and safely, and this has been validated in prospective clinical studies, could they support the operating team. They could then be used for intraoperative assistance, such as prompting the scrub nurse to prepare the next instrument or warning the team before an irreversible step, and for surgical training, such as showing trainees what an experienced surgeon would usually do next.

STABench has limitations. It covers only two procedures, LC and RARP, each derived from a single public dataset, because CholecT50 and ProstaTD v2 were the only publicly available datasets we found with sufficient video and annotations to construct a benchmark for STA. The reference answers also come from these annotations, so each example has a single correct answer, whereas at a segment boundary surgeons may consider several next actions plausible, and a prediction that differs from the annotation is not necessarily wrong. Absolute scores may therefore underestimate the VLMs, although comparisons between VLMs and rule-based predictors remain fair because all are scored against the same answers. All evaluations were also offline, without the time constraints of live surgery.

Nevertheless, because STABench is constructed from existing annotations by a fixed procedure, it can be extended to further procedures as annotated datasets become available. By pairing VLM predictions with rule-based predictors and controlled changes to the input, it makes it possible to measure whether future VLMs anticipate surgical actions more reliably.

\section{Methods}\label{sec:methods}
\subsection{Definition of surgical action triplet anticipation}\label{subsec:methods-definition}
The objective of surgical action triplet anticipation (STA) is to predict the complete set of action triplets that will occur in the next surgical segment. A surgical segment is a run of consecutive frames in which the same set of action triplets is performed.

Each surgical action triplet takes the form $\langle$instrument, verb, target$\rangle$, where the instrument denotes the surgical tool being used (e.g., hook), the verb describes the action performed by the instrument (e.g., dissect), and the target identifies the anatomical structure or object on which the action is performed (e.g., cystic artery). A complete set can contain one or several action triplets performed concurrently within the same surgical segment, i.e., $\{\langle\mathrm{instrument}_1, \mathrm{verb}_1, \mathrm{target}_1\rangle, \langle\mathrm{instrument}_2, \mathrm{verb}_2, \mathrm{target}_2\rangle, \ldots\}$.

Let $t$ denote the first frame of the next surgical segment. To predict its set of action triplets, a VLM receives:
\begin{enumerate}
    \item the $N$ input frames $[I_{t-N},I_{t-N+1},\ldots,I_{t-1}]$;
    \item the sets of action triplets of the $M$  recent surgical segments ending before the first input frame;
    \item for LC only, the name of the surgical phase at the latest video frame ($t-1$), such as Calot triangle dissection or cleaning and coagulation.
\end{enumerate}
The input video frames provide short-term visual information, while the history segments and the phase provide the workflow context. By default, $N=8$ and $M=4$.

\subsection{Construction of STABench}\label{subsec:methods-construction}
STABench covers two surgical procedures, laparoscopic cholecystectomy (LC) and robot-assisted radical prostatectomy (RARP). The LC subset is constructed from CholecT50~\cite{nwoye2022rendezvous} and the RARP subset from ProstaTD v2~\cite{chen2026prostatd}.

CholecT50 comprises 50 LC videos with 100,863 frames annotated at one frame per second. Each frame is labelled with up to three action triplets and the corresponding surgical phase. ProstaTD v2 comprises 21 RARP videos with 71,775 frames. Each frame is labelled with up to five action triplets, and no surgical phases are provided.

For both datasets, we followed the same procedure to construct STABench. We first grouped consecutive frames with identical sets of action triplets into individual surgical segments. We then excluded any segment whose action triplet set contains at least one incomplete triplet, that is, a triplet with a missing instrument, verb or target, or the entire triplet marked as unknown; such segments serve neither as targets nor as history segments. This excluded 3,198 of the 10,504 LC segments and 14,234 of the 22,912 RARP ones. Finally, we retained as prediction targets the segments that satisfy the following criteria:
\begin{enumerate}
    \item the target segment lasts for at least four frames, ensuring that it represents a sustained surgical action rather than a brief transition;
    \item eight preceding video frames are available as visual input, providing sufficient short-term visual history;
    \item four completed surgical segments occur before the first input frame, providing sufficient longer-term workflow history; and
    \item (LC only) the phase at the latest video frame is available, providing additional procedural context.
\end{enumerate}
This procedure yielded 7,120 examples, comprising 4,193 LC examples from 40 to 159 per source video and 2,927 RARP examples from 9 to 250 per source video. Each source video comes from a single operation, so examples from the same video share the patient, surgeon and anatomy and are related. Whenever other examples are used for a prediction, as in history-frequency, in-context learning and fine-tuning, they therefore come from videos other than that of the test example, and uncertainty (confidence intervals and p-values) is estimated by resampling whole videos (Section~\ref{subsec:methods-statistics}).

In addition to the eight frames, each example also includes the target set of action triplets, the triplet sets of the four history segments and, for LC only, the phase at the latest frame.

Each example also stores the annotated action triplets of its eight input frames from the source dataset. These frame labels were never given to a VLM except in the frame-labels condition, where they replace the input frames, and were otherwise used only for evaluation purposes.

\subsection{Training data of the medical VLMs}
\label{subsec:methods-medical-vlms}
We included four open-source medical VLMs to test if medical training helps with STA. The published training corpus for the Hulu-Med family includes captions and question-answer pairs from Cholec80 and PSI-AVA~\cite{jiang2025hulumedtransparentgeneralistmodel, twinanda2017endonet, valderrama2022towards}. Cholec80 contains 45 of the 50 CholecT50 videos, while PSI-AVA contributes prostatectomy videos to ProstaTD~\cite{chen2026prostatd}. MedGRPO-7B~\cite{su2026medgrpo} was trained from Qwen2.5-VL-7B-Instruct with supervised fine-tuning and multi-task reinforcement learning on medical video tasks whose sources include CholecT50. Qwen2.5-VL-7B-Surg-CholecT50~\cite{nvidia2025surgcholect50} is Qwen2.5-VL-7B-Instruct fine-tuned on frames of CholecT50 to recognise the action triplets of single frames. MedGemma-27B-Instruct~\cite{sellergren2025medgemma} lists no surgical or endoscopic training data.

\subsection{Inference settings of VLMs}\label{subsec:setting}
The inference of VLMs was performed via OpenRouter for the closed-source VLMs and with vLLM 0.25.1~\cite{kwon2023efficient} on NVIDIA H100 GPUs for the open-source VLMs. VLMs were evaluated with the following settings:
\begin{enumerate}
    \item Thinking: In the default setting, thinking was disabled for the open-source VLMs and GPT models. Gemini 3.5 Flash and Gemini 3.6 Flash do not allow thinking to be switched off completely, so they were run at the minimal thinking level (the lowest available). Claude Sonnet 5 was run with its default configuration, in which the provider adjusts the thinking effort automatically. For these three models, we verified their output files and found that no reasoning tokens were reported on STABench, so their default runs are effectively without thinking. In the thinking-on experiments, Gemini and GPT models were run with their providers' default thinking effort, with all other settings unchanged.

    \item Resolution of input frames: input frames were provided at their native resolution (854$\times$480 pixels for 47 LC videos and 1920$\times$1080 for the other three, and 640$\times$640 for RARP) and resized automatically by each VLM's own image processor.

    \item Output parsing: the prediction of a VLM is read from the JSON object in its response, and for thinking runs only from the text after the reasoning trace. Labels are matched to the vocabulary (Supplementary Table~S1) after normalising case, spacing and several spelling variants. A response without a valid JSON object or without any valid action triplet is scored as an empty prediction.

    \item Prompts: Each VLM received a system prompt and a user prompt. The system prompt defines the STA task, specifies the required output format and provides the allowed instrument, verb and target vocabularies. The user prompt provides the input frames in chronological order, the history segments' triplet sets and, for LC, the phase at the latest video frame. The VLM was instructed to return the predicted action triplet set in valid JSON format, with up to three (LC) or five (RARP) concurrent action triplets. The prompts are released with the source code (Code Availability).
\end{enumerate}

\subsection{Rule-based predictors}\label{subsec:methods-baselines}
\textbf{Random.} For each example, the predictor draws the number of action triplets uniformly between one and the maximum (three for LC and five for RARP) and then samples that many action triplets without replacement from all complete action triplets that occur in the source dataset. Its scores are the mean of five runs with different random seeds.

\textbf{CopyLast.} The prediction is the action triplet set of the latest history segment that ends before the first input frame.

\textbf{History-frequency.} For each example, the predictor looks up all examples from the other source videos of the same procedure whose most recent history segment, and on LC also the phase at $t-1$, is identical to that of the example. It predicts the action triplet set that most often followed in these examples, breaking ties in a fixed alphabetical order. If no example matches, the phase is dropped, and if there is still no match, the predictor falls back to CopyLast. For the in-context learning and fine-tuning experiments, history-frequency is instead fitted on the training folds only, using the same rule.

\subsection{In-context learning and fine-tuning}\label{subsec:methods-training}
\textbf{Folds.} The examples of each procedure were split by video into the five official cross-validation folds of the source dataset, folds 1 to 5 of CholecT50~\cite{nwoye2022datasplits} and folds 1 to 5 of ProstaTD v2~\cite{chen2026prostatd}. Each fold served once as the test fold, and the other four folds (the training folds) provided the demonstrations for ICL, the training data for fine-tuning and the data on which history-frequency was fitted.

\noindent \textbf{In-context learning.} For each test example, three demonstrations were placed in the prompt before it, each giving the inputs of an example from the training folds and its correct answer in JSON. The three demonstrations always came from three different videos and were chosen based on random sampling or similarity retrieval:
\begin{enumerate}
    \item Random: The examples of the training folds were shuffled and the first three examples from different videos were used in the order drawn.
    \item Retrieved: The candidates were the examples of the training folds of the same procedure and, on LC, only those with the same phase at the latest frame as the test example. Each example was represented by a history vector and a frame vector. The history vector counts how often each action triplet occurs in each of the four history segments, with a separate entry for every pair of history segment position and action triplet. The frame vector is the mean of the visual tokens that the vision encoder and connector of Qwen3.5-27B produce for the eight input frames, minus the mean of this vector over the examples of the training folds. The history similarity and the frame similarity of a candidate to the test example were the cosine similarities of these vectors, and each was standardised to zero mean and unit standard deviation over the candidates. History demonstrations rank the candidates by the standardised history similarity, frames demonstrations by the standardised frame similarity, and mix demonstrations by the average of the two. The demonstrations were the three highest-ranked candidates from three different videos, placed in the prompt so that the most similar demonstration is next to the test example.
\end{enumerate}

\noindent \textbf{Fine-tuning.} On the training folds of each split, Qwen3.5-27B was fine-tuned with low-rank adaptation~\cite{hu2022lora} (rank 16, alpha 32, dropout 0.05) on every linear layer of the language model, with the vision encoder and its connector frozen. Training used AdamW with an effective batch size of 16 and a constant learning rate of $10^{-4}$ after a warm-up of 0.06 epochs. The number of training epochs is fixed to three. The training examples used the same prompts and output format as at test time, and the fine-tuned VLM was evaluated with thinking off at temperature zero.

\subsection{Metrics}\label{subsec:methods-metrics}
Let $n$ be the number of examples ($n=4{,}193$ for LC and $n=2{,}927$ for RARP). For target segment $i$, let $Y_i$ denote the ground-truth set of next-segment action triplets and $\hat{Y}_i$ the predicted triplet set. An action triplet is counted as correct only when its instrument, verb and target all match. A set of action triplets can contain multiple action triplets and can contain identical action triplets.

For a predicted triplet set $A$ and a ground-truth triplet set $B$, we define $\mathrm{TP}(A,B)=|A\cap B|$, $\mathrm{FP}(A,B)=|A\setminus B|$ and $\mathrm{FN}(A,B)=|B\setminus A|$.

MicroF1 aggregates the true positives, false positives and false negatives across all target segments before calculating F1, so that frequent triplets and sets containing more triplets contribute more to the final score. With $\mathrm{TP}_i=\mathrm{TP}(\hat{Y}_i,Y_i)$, $\mathrm{FP}_i=\mathrm{FP}(\hat{Y}_i,Y_i)$ and $\mathrm{FN}_i=\mathrm{FN}(\hat{Y}_i,Y_i)$,
\begin{equation}
\mathrm{MicroF1}=
\frac{2\sum_{i=1}^{n}\mathrm{TP}_i}
{2\sum_{i=1}^{n}\mathrm{TP}_i+
\sum_{i=1}^{n}\mathrm{FP}_i+
\sum_{i=1}^{n}\mathrm{FN}_i}.
\end{equation}

ExactAcc (exact set accuracy) measures whether the model predicts the entire upcoming set of action triplets exactly. A prediction is correct if and only if it contains every ground-truth triplet and no additional triplet,
\begin{equation}
\mathrm{ExactAcc}=
\frac{1}{n}\sum_{i=1}^{n}
\mathbb{I}\left[\hat{Y}_i=Y_i\right],
\end{equation}
where $\mathbb{I}[\cdot]$ equals one when its condition is true and zero otherwise.

AnyHit (any-hit rate) measures a more tolerant condition, namely whether the model predicts at least one triplet that occurs next,
\begin{equation}
\mathrm{AnyHit}=
\frac{1}{n}\sum_{i=1}^{n}
\mathbb{I}\left[\hat{Y}_i\cap Y_i\neq\emptyset\right].
\end{equation}

Component F1 evaluates whether the model predicts the correct individual components of action triplets. For each target segment, we extract the instrument, verb or target of every triplet from the predicted and ground-truth triplet sets, and compute MicroF1 for each component type in the same way as above. For component type $c\in\{\mathrm{instrument},\mathrm{verb},\mathrm{target}\}$, let $\pi_c(Y_i)$ denote the multiset of component labels contained in $Y_i$. Then
\begin{equation}
\mathrm{ComponentF1}_{c}=
\mathrm{MicroF1}\left(
\{\pi_c(\hat{Y}_i)\}_{i=1}^{n},
\{\pi_c(Y_i)\}_{i=1}^{n}
\right).
\end{equation}
For example, Instrument F1 measures whether the predicted set contains the correct surgical tools, regardless of whether they are paired with the correct verbs and targets.

\subsection{Statistics and reproducibility}\label{subsec:methods-statistics}
Uncertainty was estimated with a source-video-level bootstrap with 2,000 resamples. Each resample draws as many source videos as the procedure has (50 for LC and 21 for RARP) with replacement and recomputes every metric from all examples of the drawn videos, because examples from the same video are not independent (Section~\ref{subsec:methods-construction}). The 95\% confidence interval of each metric is given by the 2.5th and 97.5th percentiles of its resampled values. Each VLM was compared with CopyLast and with history-frequency on the same examples and the same resamples (paired bootstrap), giving the difference in ExactAcc, AnyHit and MicroF1 with its 95\% confidence interval and a two-sided bootstrap $p$-value (Supplementary Tables~S6--S8). We describe a difference as clear when its confidence interval excludes zero, which approximately corresponds to a two-sided significance level of 0.05. The two-sided $p$-value is twice the smaller share of resampled differences at or below zero and at or above zero; it is reported to three decimals, or as $p<0.001$ when no resampled difference reaches zero, and was not corrected for multiple comparisons.

\subsection{Use of large language models}
Large language models were used to assist with code writing and manuscript editing.

\backmatter

\bmhead{Data availability}
The data of STABench are available at https://github.com/vios-s/STABench. The source videos of CholecT50 and ProstaTD v2, from which STABench was constructed, are available from their original sources~\cite{nwoye2022rendezvous,chen2026prostatd}.

\bmhead{Code availability}
STABench and the source code for evaluation are available at \url{https://github.com/vios-s/STABench}.

\bmhead{Acknowledgements}
This study was funded by the UK Research and Innovation (UKRI) Engineering and Physical Sciences Research Council (EPSRC) through Real-time Digital Twin Assisted Surgery (grant no. EP/X033686/1) and CHAI-EPSRC Causality in Healthcare AI Hub (grant no. EP/Y028856/1). The funder played no role in study design, data collection, analysis and interpretation of data, or the writing of this manuscript.

\bmhead{Author contributions}
F.C. conceived the study, designed and constructed the benchmark, designed and conducted the experiments, analysed the results, and drafted and revised the manuscript. K.V. implemented the Random and CopyLast predictors and proposed the initial clinical risk tiers. J.K. reviewed the clinical risk tiers. Y.X. provided technical support for running the VLMs. A.C.C., M.A. and J.Y. contributed to the conceptualisation of the study. S.M., Y.J., D.K., P.C., A.K., X.L., G.D.S., W.S. and S.A.T. contributed to the experimental design and the interpretation of the results. S.M., A.K., G.D.S. and S.A.T. also provided critical comments on the manuscript. P.C., A.K., X.L., G.D.S., W.S. and S.A.T. acquired the funding. S.A.T. supervised the study. All authors reviewed the manuscript and approved the final version.

\bmhead{Competing interests}
G.D.S. has received educational grants from AstraZeneca; consultancy fees from MSD, IPSEN, Clarivate and Qurin; he is clinical lead (urology) of the  National Kidney Cancer Audit and Topic Advisor for the NICE kidney cancer guideline. The remaining authors declare no competing interests.

\FloatBarrier

\bibliography{references_dev}
\clearpage
\setcounter{table}{0}\renewcommand{\thetable}{S\arabic{table}}\renewcommand{\theHtable}{S\arabic{table}}
\setcounter{figure}{0}\renewcommand{\thefigure}{S\arabic{figure}}\renewcommand{\theHfigure}{S\arabic{figure}}
\section*{Supplementary Information}
\subsection*{Supplementary Tables}
\begin{table*}[!htbp]
\centering
\caption{Component-level label vocabularies of the action triplets in STABench.}
\label{tab:supp-vocab}
\scriptsize
\setlength{\tabcolsep}{3pt}
\renewcommand{\arraystretch}{1.15}
\begin{tabularx}{\textwidth}{@{}llr>{\raggedright\arraybackslash}X@{}}
\toprule
\textbf{Subset} & \textbf{Category} & \textbf{No.} & \textbf{Vocabularies} \\
\midrule
& Instrument & 6 & grasper, bipolar, hook, scissors, clipper, irrigator \\
LC & Verb & 9 & grasp, retract, dissect, coagulate, clip, cut, aspirate, irrigate, pack \\
& Target & 14 & gallbladder, cystic plate, cystic duct, cystic artery, cystic pedicle, blood vessel, fluid, abdominal wall cavity, liver, adhesion, omentum, peritoneum, gut, specimen bag \\
\midrule
& Instrument & 7 & aspirator, clip applier, endobag, forceps, grasper, needle driver, scissors \\
RARP & Verb & 9 & bag, clip, coagulate, cut, dissect, grasp, retract, suck, suture \\
& Target & 9 & bladder, catheter, endobag, fascias, fluid, gauze, prostate, seminal vesicle, thread \\
\bottomrule
\end{tabularx}
\end{table*}

\begin{table}[!htbp]
\centering
\caption{Distribution of the number of action triplets in the target segments of STABench.}
\label{tab:supp-target-cardinality}
\small
\begin{tabular}{@{}lrr@{}}
\toprule
\textbf{Action triplets per target} & \textbf{LC} & \textbf{RARP} \\
\midrule
1 & 1,873 (44.7\%) & 255 (8.7\%) \\
2 & 2,004 (47.8\%) & 1,205 (41.2\%) \\
3 & 316 (7.5\%) & 1,115 (38.1\%) \\
4 & -- & 347 (11.8\%) \\
5 & -- & 5 (0.2\%) \\
\midrule
Total & 4,193 (100.0\%) & 2,927 (100.0\%) \\
Action triplets per example (mean) & 1.63 & 2.54 \\
\bottomrule
\end{tabular}
\end{table}

\clearpage
{\scriptsize
\setlength{\tabcolsep}{4pt}
\begin{longtable}{@{}rlrr@{}}
\caption{Frequency of every action triplet in the target segments of STABench. Count is the number of times the action triplet occurs in all target segments, and Share is its proportion of all action triplets in the target segments of that procedure.}
\label{tab:supp-triplet-frequency}\\
\toprule
\textbf{No.} & \textbf{Action triplet} & \textbf{Count} & \textbf{Share} \\
\midrule
\endfirsthead
\toprule
\textbf{No.} & \textbf{Action triplet} & \textbf{Count} & \textbf{Share} \\
\midrule
\endhead
\bottomrule
\endlastfoot
\multicolumn{4}{@{}l}{\textbf{LC}} \\
\midrule
1 & $\langle$grasper, retract, gallbladder$\rangle$ & 1,907 & 27.9\% \\
2 & $\langle$hook, dissect, gallbladder$\rangle$ & 1,204 & 17.6\% \\
3 & $\langle$grasper, retract, liver$\rangle$ & 797 & 11.7\% \\
4 & $\langle$grasper, grasp, gallbladder$\rangle$ & 384 & 5.6\% \\
5 & $\langle$grasper, grasp, specimen bag$\rangle$ & 283 & 4.1\% \\
6 & $\langle$hook, dissect, cystic duct$\rangle$ & 281 & 4.1\% \\
7 & $\langle$irrigator, aspirate, fluid$\rangle$ & 254 & 3.7\% \\
8 & $\langle$grasper, retract, omentum$\rangle$ & 185 & 2.7\% \\
9 & $\langle$hook, dissect, omentum$\rangle$ & 155 & 2.3\% \\
10 & $\langle$bipolar, coagulate, liver$\rangle$ & 123 & 1.8\% \\
11 & $\langle$clipper, clip, cystic duct$\rangle$ & 112 & 1.6\% \\
12 & $\langle$hook, dissect, cystic artery$\rangle$ & 101 & 1.5\% \\
13 & $\langle$hook, dissect, cystic plate$\rangle$ & 93 & 1.4\% \\
14 & $\langle$clipper, clip, cystic artery$\rangle$ & 74 & 1.1\% \\
15 & $\langle$grasper, retract, cystic plate$\rangle$ & 66 & 1.0\% \\
16 & $\langle$scissors, cut, cystic duct$\rangle$ & 60 & 0.9\% \\
17 & $\langle$hook, retract, gallbladder$\rangle$ & 50 & 0.7\% \\
18 & $\langle$scissors, cut, cystic artery$\rangle$ & 46 & 0.7\% \\
19 & $\langle$grasper, retract, gut$\rangle$ & 37 & 0.5\% \\
20 & $\langle$grasper, retract, cystic duct$\rangle$ & 33 & 0.5\% \\
21 & $\langle$grasper, grasp, cystic duct$\rangle$ & 31 & 0.5\% \\
22 & $\langle$hook, dissect, peritoneum$\rangle$ & 28 & 0.4\% \\
23 & $\langle$irrigator, irrigate, abdominal wall cavity$\rangle$ & 28 & 0.4\% \\
24 & $\langle$irrigator, retract, liver$\rangle$ & 28 & 0.4\% \\
25 & $\langle$grasper, pack, gallbladder$\rangle$ & 25 & 0.4\% \\
26 & $\langle$bipolar, coagulate, gallbladder$\rangle$ & 24 & 0.4\% \\
27 & $\langle$bipolar, coagulate, cystic plate$\rangle$ & 23 & 0.3\% \\
28 & $\langle$hook, coagulate, gallbladder$\rangle$ & 23 & 0.3\% \\
29 & $\langle$bipolar, coagulate, abdominal wall cavity$\rangle$ & 20 & 0.3\% \\
30 & $\langle$bipolar, coagulate, omentum$\rangle$ & 19 & 0.3\% \\
31 & $\langle$grasper, retract, peritoneum$\rangle$ & 19 & 0.3\% \\
32 & $\langle$hook, coagulate, liver$\rangle$ & 19 & 0.3\% \\
33 & $\langle$hook, retract, liver$\rangle$ & 17 & 0.3\% \\
34 & $\langle$grasper, grasp, omentum$\rangle$ & 15 & 0.2\% \\
35 & $\langle$bipolar, coagulate, blood vessel$\rangle$ & 14 & 0.2\% \\
36 & $\langle$grasper, dissect, gallbladder$\rangle$ & 14 & 0.2\% \\
37 & $\langle$bipolar, dissect, gallbladder$\rangle$ & 13 & 0.2\% \\
38 & $\langle$bipolar, retract, liver$\rangle$ & 12 & 0.2\% \\
39 & $\langle$bipolar, dissect, omentum$\rangle$ & 10 & 0.2\% \\
40 & $\langle$grasper, grasp, cystic plate$\rangle$ & 10 & 0.2\% \\
41 & $\langle$irrigator, irrigate, liver$\rangle$ & 10 & 0.2\% \\
42 & $\langle$bipolar, dissect, cystic artery$\rangle$ & 9 & 0.1\% \\
43 & $\langle$grasper, grasp, peritoneum$\rangle$ & 9 & 0.1\% \\
44 & $\langle$bipolar, dissect, cystic duct$\rangle$ & 8 & 0.1\% \\
45 & $\langle$hook, cut, peritoneum$\rangle$ & 8 & 0.1\% \\
46 & $\langle$bipolar, coagulate, cystic pedicle$\rangle$ & 7 & 0.1\% \\
47 & $\langle$scissors, dissect, omentum$\rangle$ & 7 & 0.1\% \\
48 & $\langle$bipolar, coagulate, cystic artery$\rangle$ & 6 & 0.1\% \\
49 & $\langle$clipper, clip, blood vessel$\rangle$ & 6 & 0.1\% \\
50 & $\langle$grasper, grasp, liver$\rangle$ & 6 & 0.1\% \\
51 & $\langle$hook, coagulate, blood vessel$\rangle$ & 6 & 0.1\% \\
52 & $\langle$hook, coagulate, omentum$\rangle$ & 6 & 0.1\% \\
53 & $\langle$irrigator, dissect, omentum$\rangle$ & 6 & 0.1\% \\
54 & $\langle$bipolar, grasp, liver$\rangle$ & 5 & 0.1\% \\
55 & $\langle$bipolar, grasp, specimen bag$\rangle$ & 5 & 0.1\% \\
56 & $\langle$irrigator, dissect, cystic pedicle$\rangle$ & 5 & 0.1\% \\
57 & $\langle$scissors, dissect, gallbladder$\rangle$ & 5 & 0.1\% \\
58 & $\langle$bipolar, retract, omentum$\rangle$ & 4 & 0.1\% \\
59 & $\langle$clipper, clip, cystic plate$\rangle$ & 4 & 0.1\% \\
60 & $\langle$grasper, dissect, cystic plate$\rangle$ & 4 & 0.1\% \\
61 & $\langle$grasper, grasp, cystic artery$\rangle$ & 4 & 0.1\% \\
62 & $\langle$hook, coagulate, cystic duct$\rangle$ & 4 & 0.1\% \\
63 & $\langle$irrigator, retract, gallbladder$\rangle$ & 4 & 0.1\% \\
64 & $\langle$irrigator, retract, omentum$\rangle$ & 4 & 0.1\% \\
65 & $\langle$scissors, cut, liver$\rangle$ & 4 & 0.1\% \\
66 & $\langle$bipolar, coagulate, peritoneum$\rangle$ & 3 & $<$0.1\% \\
67 & $\langle$bipolar, dissect, cystic plate$\rangle$ & 3 & $<$0.1\% \\
68 & $\langle$bipolar, retract, gallbladder$\rangle$ & 3 & $<$0.1\% \\
69 & $\langle$grasper, grasp, cystic pedicle$\rangle$ & 3 & $<$0.1\% \\
70 & $\langle$grasper, retract, cystic pedicle$\rangle$ & 3 & $<$0.1\% \\
71 & $\langle$irrigator, dissect, gallbladder$\rangle$ & 3 & $<$0.1\% \\
72 & $\langle$bipolar, coagulate, cystic duct$\rangle$ & 2 & $<$0.1\% \\
73 & $\langle$bipolar, dissect, adhesion$\rangle$ & 2 & $<$0.1\% \\
74 & $\langle$bipolar, retract, cystic duct$\rangle$ & 2 & $<$0.1\% \\
75 & $\langle$grasper, grasp, gut$\rangle$ & 2 & $<$0.1\% \\
76 & $\langle$hook, cut, blood vessel$\rangle$ & 2 & $<$0.1\% \\
77 & $\langle$irrigator, irrigate, cystic pedicle$\rangle$ & 2 & $<$0.1\% \\
78 & $\langle$scissors, coagulate, omentum$\rangle$ & 2 & $<$0.1\% \\
79 & $\langle$scissors, cut, blood vessel$\rangle$ & 2 & $<$0.1\% \\
80 & $\langle$scissors, cut, peritoneum$\rangle$ & 2 & $<$0.1\% \\
81 & $\langle$bipolar, grasp, cystic plate$\rangle$ & 1 & $<$0.1\% \\
82 & $\langle$clipper, clip, cystic pedicle$\rangle$ & 1 & $<$0.1\% \\
83 & $\langle$hook, coagulate, cystic artery$\rangle$ & 1 & $<$0.1\% \\
84 & $\langle$hook, coagulate, cystic pedicle$\rangle$ & 1 & $<$0.1\% \\
85 & $\langle$hook, coagulate, cystic plate$\rangle$ & 1 & $<$0.1\% \\
86 & $\langle$hook, dissect, blood vessel$\rangle$ & 1 & $<$0.1\% \\
87 & $\langle$irrigator, dissect, cystic duct$\rangle$ & 1 & $<$0.1\% \\
88 & $\langle$irrigator, dissect, cystic plate$\rangle$ & 1 & $<$0.1\% \\
89 & $\langle$scissors, cut, cystic plate$\rangle$ & 1 & $<$0.1\% \\
90 & $\langle$scissors, dissect, cystic plate$\rangle$ & 1 & $<$0.1\% \\
\midrule
 & \textbf{Total} & \textbf{6,829} & \textbf{100.0\%} \\
\midrule
\multicolumn{4}{@{}l}{\textbf{RARP}} \\
\midrule
1 & $\langle$aspirator, suck, fluid$\rangle$ & 644 & 8.7\% \\
2 & $\langle$forceps, retract, prostate$\rangle$ & 603 & 8.1\% \\
3 & $\langle$scissors, cut, prostate$\rangle$ & 514 & 6.9\% \\
4 & $\langle$forceps, retract, bladder$\rangle$ & 505 & 6.8\% \\
5 & $\langle$forceps, retract, seminal vesicle$\rangle$ & 469 & 6.3\% \\
6 & $\langle$scissors, dissect, fascias$\rangle$ & 433 & 5.8\% \\
7 & $\langle$needle driver, grasp, thread$\rangle$ & 408 & 5.5\% \\
8 & $\langle$aspirator, retract, bladder$\rangle$ & 398 & 5.4\% \\
9 & $\langle$forceps, retract, fascias$\rangle$ & 397 & 5.4\% \\
10 & $\langle$grasper, retract, seminal vesicle$\rangle$ & 355 & 4.8\% \\
11 & $\langle$scissors, dissect, prostate$\rangle$ & 353 & 4.8\% \\
12 & $\langle$scissors, dissect, seminal vesicle$\rangle$ & 348 & 4.7\% \\
13 & $\langle$scissors, cut, bladder$\rangle$ & 295 & 4.0\% \\
14 & $\langle$grasper, retract, prostate$\rangle$ & 227 & 3.1\% \\
15 & $\langle$scissors, retract, prostate$\rangle$ & 148 & 2.0\% \\
16 & $\langle$aspirator, retract, fascias$\rangle$ & 100 & 1.4\% \\
17 & $\langle$grasper, retract, bladder$\rangle$ & 97 & 1.3\% \\
18 & $\langle$needle driver, suture, bladder$\rangle$ & 88 & 1.2\% \\
19 & $\langle$forceps, coagulate, prostate$\rangle$ & 86 & 1.2\% \\
20 & $\langle$forceps, grasp, thread$\rangle$ & 86 & 1.2\% \\
21 & $\langle$aspirator, retract, prostate$\rangle$ & 74 & 1.0\% \\
22 & $\langle$scissors, cut, seminal vesicle$\rangle$ & 70 & 0.9\% \\
23 & $\langle$scissors, retract, seminal vesicle$\rangle$ & 70 & 0.9\% \\
24 & $\langle$scissors, retract, bladder$\rangle$ & 56 & 0.8\% \\
25 & $\langle$grasper, retract, fascias$\rangle$ & 54 & 0.7\% \\
26 & $\langle$clip applier, clip, prostate$\rangle$ & 51 & 0.7\% \\
27 & $\langle$scissors, retract, fascias$\rangle$ & 51 & 0.7\% \\
28 & $\langle$forceps, coagulate, seminal vesicle$\rangle$ & 46 & 0.6\% \\
29 & $\langle$needle driver, retract, bladder$\rangle$ & 42 & 0.6\% \\
30 & $\langle$scissors, cut, fascias$\rangle$ & 40 & 0.5\% \\
31 & $\langle$scissors, dissect, bladder$\rangle$ & 34 & 0.5\% \\
32 & $\langle$aspirator, retract, seminal vesicle$\rangle$ & 30 & 0.4\% \\
33 & $\langle$needle driver, suture, prostate$\rangle$ & 30 & 0.4\% \\
34 & $\langle$forceps, coagulate, bladder$\rangle$ & 23 & 0.3\% \\
35 & $\langle$forceps, coagulate, fascias$\rangle$ & 20 & 0.3\% \\
36 & $\langle$clip applier, clip, fascias$\rangle$ & 17 & 0.2\% \\
37 & $\langle$clip applier, clip, seminal vesicle$\rangle$ & 14 & 0.2\% \\
38 & $\langle$clip applier, clip, bladder$\rangle$ & 12 & 0.2\% \\
39 & $\langle$needle driver, retract, fascias$\rangle$ & 12 & 0.2\% \\
40 & $\langle$endobag, bag, prostate$\rangle$ & 11 & 0.2\% \\
41 & $\langle$forceps, grasp, endobag$\rangle$ & 8 & 0.1\% \\
42 & $\langle$forceps, grasp, fascias$\rangle$ & 8 & 0.1\% \\
43 & $\langle$forceps, grasp, gauze$\rangle$ & 8 & 0.1\% \\
44 & $\langle$forceps, suture, prostate$\rangle$ & 8 & 0.1\% \\
45 & $\langle$scissors, coagulate, fascias$\rangle$ & 8 & 0.1\% \\
46 & $\langle$forceps, dissect, fascias$\rangle$ & 6 & 0.1\% \\
47 & $\langle$grasper, grasp, endobag$\rangle$ & 6 & 0.1\% \\
48 & $\langle$scissors, coagulate, bladder$\rangle$ & 6 & 0.1\% \\
49 & $\langle$grasper, grasp, prostate$\rangle$ & 5 & 0.1\% \\
50 & $\langle$scissors, coagulate, seminal vesicle$\rangle$ & 5 & 0.1\% \\
51 & $\langle$forceps, suture, bladder$\rangle$ & 4 & 0.1\% \\
52 & $\langle$forceps, grasp, catheter$\rangle$ & 3 & $<$0.1\% \\
53 & $\langle$needle driver, retract, prostate$\rangle$ & 3 & $<$0.1\% \\
54 & $\langle$needle driver, suture, fascias$\rangle$ & 3 & $<$0.1\% \\
55 & $\langle$scissors, coagulate, prostate$\rangle$ & 3 & $<$0.1\% \\
56 & $\langle$scissors, retract, catheter$\rangle$ & 3 & $<$0.1\% \\
57 & $\langle$scissors, retract, endobag$\rangle$ & 3 & $<$0.1\% \\
58 & $\langle$forceps, dissect, prostate$\rangle$ & 2 & $<$0.1\% \\
59 & $\langle$forceps, grasp, seminal vesicle$\rangle$ & 2 & $<$0.1\% \\
60 & $\langle$grasper, grasp, catheter$\rangle$ & 2 & $<$0.1\% \\
61 & $\langle$grasper, grasp, thread$\rangle$ & 2 & $<$0.1\% \\
62 & $\langle$scissors, cut, catheter$\rangle$ & 2 & $<$0.1\% \\
63 & $\langle$scissors, cut, thread$\rangle$ & 2 & $<$0.1\% \\
64 & $\langle$scissors, retract, gauze$\rangle$ & 2 & $<$0.1\% \\
65 & $\langle$clip applier, clip, endobag$\rangle$ & 1 & $<$0.1\% \\
66 & $\langle$forceps, dissect, seminal vesicle$\rangle$ & 1 & $<$0.1\% \\
67 & $\langle$forceps, retract, endobag$\rangle$ & 1 & $<$0.1\% \\
68 & $\langle$forceps, suture, fascias$\rangle$ & 1 & $<$0.1\% \\
69 & $\langle$grasper, grasp, fascias$\rangle$ & 1 & $<$0.1\% \\
70 & $\langle$needle driver, grasp, bladder$\rangle$ & 1 & $<$0.1\% \\
71 & $\langle$needle driver, grasp, catheter$\rangle$ & 1 & $<$0.1\% \\
72 & $\langle$needle driver, grasp, endobag$\rangle$ & 1 & $<$0.1\% \\
\midrule
 & \textbf{Total} & \textbf{7,423} & \textbf{100.0\%} \\
\end{longtable}
}

\clearpage
\begin{table*}[!htbp]
\centering
\caption{Anticipation performance of the rule-based predictors and the VLMs on STABench (data for Fig.~2). Each value is given with its 95\% confidence interval from a bootstrap (2,000 resamples; Methods Section~4.8). Random is the mean of five runs with different seeds; its interval is computed in the same way from the five-run mean.}
\label{tab:supp-main-scores}
\scriptsize
\setlength{\tabcolsep}{3pt}
\renewcommand{\arraystretch}{1.05}
\begin{adjustbox}{max width=\textwidth}
\begin{tabular}{llll}
\toprule
\textbf{Predictor} & \textbf{ExactAcc (\%)} & \textbf{AnyHit (\%)} & \textbf{MicroF1} \\
\midrule
\multicolumn{4}{l}{\textbf{LC}} \\
\multicolumn{4}{l}{\textit{Rule-based predictors}} \\
Random & 0.1 [0.1, 0.1] & 3.3 [3.0, 3.5] & 0.018 [0.017, 0.019] \\
CopyLast & 23.6 [22.0, 25.1] & 72.7 [69.7, 75.8] & 0.564 [0.544, 0.583] \\
History-frequency & 26.7 [24.9, 28.3] & 73.8 [70.7, 76.7] & 0.574 [0.552, 0.594] \\
\multicolumn{4}{l}{\textit{Closed-source general-purpose}} \\
Gemini 3.5 Flash & 15.3 [14.1, 16.6] & 61.7 [57.9, 65.3] & 0.459 [0.436, 0.480] \\
Gemini 3.6 Flash & 21.7 [20.1, 23.3] & 72.9 [69.5, 76.0] & 0.550 [0.528, 0.569] \\
Claude Sonnet 5 & 11.2 [9.8, 12.6] & 67.3 [63.8, 70.4] & 0.454 [0.430, 0.474] \\
GPT-5.6 Luna & 6.7 [5.5, 7.9] & 62.8 [59.4, 65.9] & 0.395 [0.373, 0.415] \\
GPT-5.6 Terra & 16.2 [14.7, 17.8] & 72.9 [69.3, 76.2] & 0.508 [0.486, 0.527] \\
\multicolumn{4}{l}{\textit{Open-source general-purpose}} \\
Qwen3.5-4B & 0.8 [0.6, 1.1] & 28.8 [25.1, 32.4] & 0.166 [0.145, 0.186] \\
Qwen3.5-9B & 3.0 [2.4, 3.7] & 47.3 [43.2, 51.7] & 0.296 [0.272, 0.320] \\
Qwen3.5-27B & 13.0 [11.7, 14.3] & 72.0 [68.0, 75.8] & 0.482 [0.455, 0.506] \\
InternVL3.5-8B & 13.8 [12.4, 15.2] & 72.6 [69.5, 75.6] & 0.510 [0.490, 0.529] \\
Molmo2-O-7B & 3.5 [2.8, 4.2] & 55.6 [52.6, 58.6] & 0.312 [0.293, 0.331] \\
Qwen2.5-VL-7B & 1.6 [1.2, 2.0] & 23.9 [21.7, 26.0] & 0.147 [0.134, 0.160] \\
\multicolumn{4}{l}{\textit{Open-source medical}} \\
Hulu-Med-27B & 11.7 [10.4, 13.1] & 60.2 [56.7, 63.4] & 0.418 [0.396, 0.439] \\
MedGemma-27B & 6.8 [5.7, 8.1] & 25.8 [23.9, 27.6] & 0.186 [0.172, 0.199] \\
MedGRPO-7B & 1.8 [1.3, 2.4] & 42.6 [38.5, 46.5] & 0.264 [0.240, 0.286] \\
Qwen2.5-VL-7B-Surg & 14.7 [13.3, 16.2] & 62.7 [60.0, 64.9] & 0.448 [0.429, 0.465] \\
\midrule
\multicolumn{4}{l}{\textbf{RARP}} \\
\multicolumn{4}{l}{\textit{Rule-based predictors}} \\
Random & 0.0 [0.0, 0.0] & 8.6 [8.1, 9.2] & 0.032 [0.031, 0.034] \\
CopyLast & 20.4 [18.4, 22.1] & 84.2 [81.6, 87.2] & 0.610 [0.588, 0.632] \\
History-frequency & 19.6 [16.0, 23.0] & 83.8 [81.3, 86.1] & 0.575 [0.554, 0.594] \\
\multicolumn{4}{l}{\textit{Closed-source general-purpose}} \\
Gemini 3.5 Flash & 15.8 [11.4, 20.3] & 71.2 [67.8, 74.2] & 0.518 [0.484, 0.547] \\
Gemini 3.6 Flash & 21.5 [17.7, 25.6] & 81.8 [78.1, 84.7] & 0.598 [0.564, 0.626] \\
Claude Sonnet 5 & 18.5 [15.4, 21.5] & 82.2 [79.9, 84.8] & 0.565 [0.540, 0.587] \\
GPT-5.6 Luna & 17.2 [12.8, 21.4] & 86.5 [83.7, 88.9] & 0.573 [0.539, 0.605] \\
GPT-5.6 Terra & 20.8 [17.3, 24.2] & 86.2 [83.6, 88.6] & 0.600 [0.572, 0.626] \\
\multicolumn{4}{l}{\textit{Open-source general-purpose}} \\
Qwen3.5-4B & 4.8 [3.3, 6.5] & 40.0 [36.0, 43.9] & 0.236 [0.209, 0.261] \\
Qwen3.5-9B & 9.6 [6.9, 12.2] & 64.0 [59.1, 68.0] & 0.382 [0.348, 0.411] \\
Qwen3.5-27B & 16.8 [11.7, 22.0] & 73.2 [68.9, 77.0] & 0.500 [0.458, 0.541] \\
InternVL3.5-8B & 6.4 [5.2, 7.6] & 55.8 [48.9, 63.1] & 0.350 [0.311, 0.387] \\
Molmo2-O-7B & 6.0 [4.7, 7.1] & 53.0 [48.4, 57.8] & 0.325 [0.298, 0.351] \\
Qwen2.5-VL-7B & 6.9 [4.6, 9.3] & 47.9 [41.3, 54.3] & 0.270 [0.226, 0.316] \\
\multicolumn{4}{l}{\textit{Open-source medical}} \\
Hulu-Med-27B & 14.7 [9.5, 19.9] & 75.6 [70.0, 80.3] & 0.487 [0.440, 0.532] \\
MedGemma-27B & 0.7 [0.2, 1.2] & 14.7 [11.9, 17.9] & 0.087 [0.070, 0.106] \\
MedGRPO-7B & 0.6 [0.4, 0.9] & 27.0 [24.1, 30.3] & 0.139 [0.126, 0.154] \\
Qwen2.5-VL-7B-Surg & 3.0 [1.9, 4.2] & 58.7 [53.2, 62.9] & 0.316 [0.286, 0.338] \\
\bottomrule
\end{tabular}
\end{adjustbox}
\end{table*}

\clearpage
\begin{table*}[!htbp]
\centering
\caption{Component F1 scores of the rule-based predictors and the VLMs on STABench. Each value is given with its 95\% confidence interval from a bootstrap (2,000 resamples; Methods Section~4.8). Random is the mean of five runs with different seeds; its interval is computed in the same way from the five-run mean.}
\label{tab:supp-main-components}
\scriptsize
\setlength{\tabcolsep}{3pt}
\renewcommand{\arraystretch}{1.05}
\begin{adjustbox}{max width=\textwidth}
\begin{tabular}{llll}
\toprule
\textbf{Predictor} & \textbf{Instrument F1} & \textbf{Verb F1} & \textbf{Target F1} \\
\midrule
\multicolumn{4}{l}{\textbf{LC}} \\
\multicolumn{4}{l}{\textit{Rule-based predictors}} \\
Random & 0.308 [0.304, 0.313] & 0.280 [0.273, 0.287] & 0.159 [0.154, 0.164] \\
CopyLast & 0.705 [0.689, 0.719] & 0.643 [0.625, 0.661] & 0.654 [0.639, 0.669] \\
History-frequency & 0.697 [0.680, 0.712] & 0.651 [0.632, 0.669] & 0.662 [0.647, 0.676] \\
\multicolumn{4}{l}{\textit{Closed-source general-purpose}} \\
Gemini 3.5 Flash & 0.710 [0.693, 0.726] & 0.661 [0.644, 0.676] & 0.547 [0.524, 0.567] \\
Gemini 3.6 Flash & 0.767 [0.753, 0.780] & 0.696 [0.678, 0.712] & 0.640 [0.620, 0.657] \\
Claude Sonnet 5 & 0.672 [0.655, 0.688] & 0.626 [0.606, 0.644] & 0.561 [0.540, 0.579] \\
GPT-5.6 Luna & 0.667 [0.652, 0.683] & 0.616 [0.597, 0.635] & 0.484 [0.462, 0.506] \\
GPT-5.6 Terra & 0.746 [0.731, 0.760] & 0.702 [0.685, 0.717] & 0.583 [0.561, 0.602] \\
\multicolumn{4}{l}{\textit{Open-source general-purpose}} \\
Qwen3.5-4B & 0.421 [0.403, 0.439] & 0.389 [0.367, 0.409] & 0.264 [0.246, 0.282] \\
Qwen3.5-9B & 0.659 [0.644, 0.674] & 0.592 [0.568, 0.614] & 0.403 [0.388, 0.420] \\
Qwen3.5-27B & 0.748 [0.733, 0.762] & 0.689 [0.668, 0.708] & 0.570 [0.549, 0.589] \\
InternVL3.5-8B & 0.681 [0.667, 0.695] & 0.635 [0.618, 0.651] & 0.594 [0.579, 0.610] \\
Molmo2-O-7B & 0.600 [0.583, 0.618] & 0.532 [0.513, 0.551] & 0.408 [0.393, 0.423] \\
Qwen2.5-VL-7B & 0.380 [0.363, 0.396] & 0.322 [0.304, 0.338] & 0.262 [0.248, 0.276] \\
\multicolumn{4}{l}{\textit{Open-source medical}} \\
Hulu-Med-27B & 0.718 [0.703, 0.733] & 0.647 [0.631, 0.664] & 0.496 [0.475, 0.516] \\
MedGemma-27B & 0.480 [0.463, 0.498] & 0.405 [0.389, 0.424] & 0.265 [0.249, 0.280] \\
MedGRPO-7B & 0.663 [0.647, 0.678] & 0.580 [0.554, 0.602] & 0.384 [0.370, 0.397] \\
Qwen2.5-VL-7B-Surg & 0.685 [0.671, 0.700] & 0.599 [0.579, 0.616] & 0.557 [0.544, 0.569] \\
\midrule
\multicolumn{4}{l}{\textbf{RARP}} \\
\multicolumn{4}{l}{\textit{Rule-based predictors}} \\
Random & 0.420 [0.402, 0.435] & 0.316 [0.305, 0.326] & 0.234 [0.220, 0.246] \\
CopyLast & 0.830 [0.810, 0.849] & 0.687 [0.664, 0.710] & 0.755 [0.735, 0.771] \\
History-frequency & 0.835 [0.819, 0.851] & 0.676 [0.661, 0.690] & 0.730 [0.714, 0.744] \\
\multicolumn{4}{l}{\textit{Closed-source general-purpose}} \\
Gemini 3.5 Flash & 0.726 [0.705, 0.745] & 0.593 [0.564, 0.618] & 0.659 [0.634, 0.680] \\
Gemini 3.6 Flash & 0.812 [0.792, 0.829] & 0.686 [0.660, 0.709] & 0.727 [0.700, 0.750] \\
Claude Sonnet 5 & 0.829 [0.810, 0.850] & 0.679 [0.658, 0.697] & 0.715 [0.691, 0.734] \\
GPT-5.6 Luna & 0.841 [0.823, 0.857] & 0.669 [0.644, 0.691] & 0.712 [0.680, 0.739] \\
GPT-5.6 Terra & 0.832 [0.813, 0.850] & 0.690 [0.670, 0.708] & 0.753 [0.730, 0.772] \\
\multicolumn{4}{l}{\textit{Open-source general-purpose}} \\
Qwen3.5-4B & 0.413 [0.383, 0.447] & 0.403 [0.378, 0.425] & 0.458 [0.402, 0.517] \\
Qwen3.5-9B & 0.695 [0.676, 0.714] & 0.540 [0.515, 0.562] & 0.589 [0.542, 0.633] \\
Qwen3.5-27B & 0.814 [0.800, 0.829] & 0.650 [0.616, 0.678] & 0.646 [0.609, 0.678] \\
InternVL3.5-8B & 0.635 [0.590, 0.669] & 0.494 [0.457, 0.534] & 0.542 [0.505, 0.578] \\
Molmo2-O-7B & 0.665 [0.627, 0.694] & 0.481 [0.459, 0.504] & 0.538 [0.513, 0.565] \\
Qwen2.5-VL-7B & 0.720 [0.672, 0.753] & 0.578 [0.550, 0.602] & 0.429 [0.367, 0.498] \\
\multicolumn{4}{l}{\textit{Open-source medical}} \\
Hulu-Med-27B & 0.821 [0.803, 0.837] & 0.584 [0.547, 0.618] & 0.650 [0.608, 0.692] \\
MedGemma-27B & 0.347 [0.309, 0.387] & 0.169 [0.144, 0.200] & 0.281 [0.256, 0.306] \\
MedGRPO-7B & 0.486 [0.453, 0.523] & 0.503 [0.472, 0.536] & 0.390 [0.366, 0.415] \\
Qwen2.5-VL-7B-Surg & 0.541 [0.506, 0.570] & 0.621 [0.585, 0.651] & 0.617 [0.582, 0.647] \\
\bottomrule
\end{tabular}
\end{adjustbox}
\end{table*}

\clearpage
\begin{table*}[!htbp]
\centering
\caption{Paired differences in MicroF1 between each VLM and the two rule-based predictors, CopyLast and history-frequency. Each difference is the VLM minus the rule-based predictor, with its 95\% confidence interval from a paired bootstrap (2,000 resamples) and the two-sided bootstrap $p$-value (Methods Section~4.8). Bold marks differences whose confidence interval excludes zero.}
\label{tab:supp-main-diff-microf1}
\scriptsize
\setlength{\tabcolsep}{3pt}
\renewcommand{\arraystretch}{1.05}
\begin{adjustbox}{max width=\textwidth}
\begin{tabular}{llrlr}
\toprule
& \multicolumn{2}{c}{\textbf{Against CopyLast}} & \multicolumn{2}{c}{\textbf{Against history-frequency}} \\
\cmidrule(lr){2-3}\cmidrule(lr){4-5}
\textbf{VLM} & $\Delta$MicroF1 [95\% CI] & $p$ & $\Delta$MicroF1 [95\% CI] & $p$ \\
\midrule
\multicolumn{5}{l}{\textbf{LC}} \\
\multicolumn{5}{l}{\textit{Closed-source general-purpose}} \\
Gemini 3.5 Flash & \textbf{\boldmath{}$-$0.105 [$-$0.126, $-$0.085]} & $<$0.001 & \textbf{\boldmath{}$-$0.115 [$-$0.134, $-$0.098]} & $<$0.001 \\
Gemini 3.6 Flash & $-$0.014 [$-$0.032, $+$0.004] & 0.114 & \textbf{\boldmath{}$-$0.024 [$-$0.038, $-$0.011]} & 0.001 \\
Claude Sonnet 5 & \textbf{\boldmath{}$-$0.110 [$-$0.135, $-$0.087]} & $<$0.001 & \textbf{\boldmath{}$-$0.120 [$-$0.140, $-$0.101]} & $<$0.001 \\
GPT-5.6 Luna & \textbf{\boldmath{}$-$0.169 [$-$0.192, $-$0.145]} & $<$0.001 & \textbf{\boldmath{}$-$0.180 [$-$0.199, $-$0.158]} & $<$0.001 \\
GPT-5.6 Terra & \textbf{\boldmath{}$-$0.056 [$-$0.077, $-$0.035]} & $<$0.001 & \textbf{\boldmath{}$-$0.066 [$-$0.084, $-$0.046]} & $<$0.001 \\
\multicolumn{5}{l}{\textit{Open-source general-purpose}} \\
Qwen3.5-4B & \textbf{\boldmath{}$-$0.398 [$-$0.422, $-$0.374]} & $<$0.001 & \textbf{\boldmath{}$-$0.408 [$-$0.431, $-$0.387]} & $<$0.001 \\
Qwen3.5-9B & \textbf{\boldmath{}$-$0.268 [$-$0.290, $-$0.247]} & $<$0.001 & \textbf{\boldmath{}$-$0.278 [$-$0.297, $-$0.261]} & $<$0.001 \\
Qwen3.5-27B & \textbf{\boldmath{}$-$0.082 [$-$0.107, $-$0.058]} & $<$0.001 & \textbf{\boldmath{}$-$0.093 [$-$0.112, $-$0.075]} & $<$0.001 \\
InternVL3.5-8B & \textbf{\boldmath{}$-$0.054 [$-$0.067, $-$0.041]} & $<$0.001 & \textbf{\boldmath{}$-$0.064 [$-$0.080, $-$0.048]} & $<$0.001 \\
Molmo2-O-7B & \textbf{\boldmath{}$-$0.252 [$-$0.269, $-$0.236]} & $<$0.001 & \textbf{\boldmath{}$-$0.262 [$-$0.283, $-$0.241]} & $<$0.001 \\
Qwen2.5-VL-7B & \textbf{\boldmath{}$-$0.417 [$-$0.439, $-$0.394]} & $<$0.001 & \textbf{\boldmath{}$-$0.427 [$-$0.448, $-$0.404]} & $<$0.001 \\
\multicolumn{5}{l}{\textit{Open-source medical}} \\
Hulu-Med-27B & \textbf{\boldmath{}$-$0.146 [$-$0.169, $-$0.124]} & $<$0.001 & \textbf{\boldmath{}$-$0.156 [$-$0.174, $-$0.137]} & $<$0.001 \\
MedGemma-27B & \textbf{\boldmath{}$-$0.378 [$-$0.399, $-$0.356]} & $<$0.001 & \textbf{\boldmath{}$-$0.388 [$-$0.410, $-$0.363]} & $<$0.001 \\
MedGRPO-7B & \textbf{\boldmath{}$-$0.299 [$-$0.323, $-$0.276]} & $<$0.001 & \textbf{\boldmath{}$-$0.310 [$-$0.329, $-$0.292]} & $<$0.001 \\
Qwen2.5-VL-7B-Surg & \textbf{\boldmath{}$-$0.116 [$-$0.136, $-$0.097]} & $<$0.001 & \textbf{\boldmath{}$-$0.126 [$-$0.144, $-$0.109]} & $<$0.001 \\
\midrule
\multicolumn{5}{l}{\textbf{RARP}} \\
\multicolumn{5}{l}{\textit{Closed-source general-purpose}} \\
Gemini 3.5 Flash & \textbf{\boldmath{}$-$0.092 [$-$0.121, $-$0.063]} & $<$0.001 & \textbf{\boldmath{}$-$0.057 [$-$0.079, $-$0.039]} & $<$0.001 \\
Gemini 3.6 Flash & $-$0.012 [$-$0.037, $+$0.014] & 0.360 & \textbf{\boldmath{}$+$0.023 [$+$0.003, $+$0.039]} & 0.018 \\
Claude Sonnet 5 & \textbf{\boldmath{}$-$0.045 [$-$0.065, $-$0.026]} & $<$0.001 & $-$0.010 [$-$0.029, $+$0.008] & 0.293 \\
GPT-5.6 Luna & \textbf{\boldmath{}$-$0.036 [$-$0.067, $-$0.003]} & 0.029 & $-$0.001 [$-$0.024, $+$0.020] & 0.856 \\
GPT-5.6 Terra & $-$0.009 [$-$0.030, $+$0.012] & 0.369 & \textbf{\boldmath{}$+$0.025 [$+$0.009, $+$0.040]} & 0.004 \\
\multicolumn{5}{l}{\textit{Open-source general-purpose}} \\
Qwen3.5-4B & \textbf{\boldmath{}$-$0.374 [$-$0.402, $-$0.348]} & $<$0.001 & \textbf{\boldmath{}$-$0.339 [$-$0.360, $-$0.319]} & $<$0.001 \\
Qwen3.5-9B & \textbf{\boldmath{}$-$0.228 [$-$0.263, $-$0.195]} & $<$0.001 & \textbf{\boldmath{}$-$0.193 [$-$0.216, $-$0.173]} & $<$0.001 \\
Qwen3.5-27B & \textbf{\boldmath{}$-$0.110 [$-$0.157, $-$0.063]} & $<$0.001 & \textbf{\boldmath{}$-$0.075 [$-$0.110, $-$0.044]} & $<$0.001 \\
InternVL3.5-8B & \textbf{\boldmath{}$-$0.260 [$-$0.291, $-$0.230]} & $<$0.001 & \textbf{\boldmath{}$-$0.225 [$-$0.267, $-$0.186]} & $<$0.001 \\
Molmo2-O-7B & \textbf{\boldmath{}$-$0.285 [$-$0.314, $-$0.255]} & $<$0.001 & \textbf{\boldmath{}$-$0.250 [$-$0.279, $-$0.223]} & $<$0.001 \\
Qwen2.5-VL-7B & \textbf{\boldmath{}$-$0.339 [$-$0.390, $-$0.286]} & $<$0.001 & \textbf{\boldmath{}$-$0.305 [$-$0.342, $-$0.266]} & $<$0.001 \\
\multicolumn{5}{l}{\textit{Open-source medical}} \\
Hulu-Med-27B & \textbf{\boldmath{}$-$0.122 [$-$0.168, $-$0.075]} & $<$0.001 & \textbf{\boldmath{}$-$0.088 [$-$0.123, $-$0.054]} & $<$0.001 \\
MedGemma-27B & \textbf{\boldmath{}$-$0.522 [$-$0.547, $-$0.495]} & $<$0.001 & \textbf{\boldmath{}$-$0.488 [$-$0.512, $-$0.462]} & $<$0.001 \\
MedGRPO-7B & \textbf{\boldmath{}$-$0.470 [$-$0.494, $-$0.446]} & $<$0.001 & \textbf{\boldmath{}$-$0.436 [$-$0.459, $-$0.412]} & $<$0.001 \\
Qwen2.5-VL-7B-Surg & \textbf{\boldmath{}$-$0.294 [$-$0.323, $-$0.267]} & $<$0.001 & \textbf{\boldmath{}$-$0.259 [$-$0.281, $-$0.242]} & $<$0.001 \\
\bottomrule
\end{tabular}
\end{adjustbox}
\end{table*}

\clearpage
\begin{table*}[!htbp]
\centering
\caption{Paired differences in ExactAcc between each VLM and the two rule-based predictors, CopyLast and history-frequency. Each difference is the VLM minus the rule-based predictor, in percentage points, with its 95\% confidence interval from a paired bootstrap (2,000 resamples) and the two-sided bootstrap $p$-value (Methods Section~4.8). Bold marks differences whose confidence interval excludes zero.}
\label{tab:supp-main-diff-exactacc}
\scriptsize
\setlength{\tabcolsep}{3pt}
\renewcommand{\arraystretch}{1.05}
\begin{adjustbox}{max width=\textwidth}
\begin{tabular}{llrlr}
\toprule
& \multicolumn{2}{c}{\textbf{Against CopyLast}} & \multicolumn{2}{c}{\textbf{Against history-frequency}} \\
\cmidrule(lr){2-3}\cmidrule(lr){4-5}
\textbf{VLM} & $\Delta$ExactAcc [95\% CI] & $p$ & $\Delta$ExactAcc [95\% CI] & $p$ \\
\midrule
\multicolumn{5}{l}{\textbf{LC}} \\
\multicolumn{5}{l}{\textit{Closed-source general-purpose}} \\
Gemini 3.5 Flash & \textbf{\boldmath{}$-$8.2 [$-$10.0, $-$6.5]} & $<$0.001 & \textbf{\boldmath{}$-$11.3 [$-$13.1, $-$9.5]} & $<$0.001 \\
Gemini 3.6 Flash & $-$1.8 [$-$3.8, $+$0.0] & 0.058 & \textbf{\boldmath{}$-$4.9 [$-$6.6, $-$3.3]} & $<$0.001 \\
Claude Sonnet 5 & \textbf{\boldmath{}$-$12.4 [$-$14.2, $-$10.4]} & $<$0.001 & \textbf{\boldmath{}$-$15.5 [$-$17.4, $-$13.5]} & $<$0.001 \\
GPT-5.6 Luna & \textbf{\boldmath{}$-$16.9 [$-$18.5, $-$15.2]} & $<$0.001 & \textbf{\boldmath{}$-$20.0 [$-$21.7, $-$18.3]} & $<$0.001 \\
GPT-5.6 Terra & \textbf{\boldmath{}$-$7.4 [$-$9.3, $-$5.3]} & $<$0.001 & \textbf{\boldmath{}$-$10.4 [$-$12.5, $-$8.2]} & $<$0.001 \\
\multicolumn{5}{l}{\textit{Open-source general-purpose}} \\
Qwen3.5-4B & \textbf{\boldmath{}$-$22.8 [$-$24.3, $-$21.2]} & $<$0.001 & \textbf{\boldmath{}$-$25.9 [$-$27.5, $-$24.1]} & $<$0.001 \\
Qwen3.5-9B & \textbf{\boldmath{}$-$20.6 [$-$22.2, $-$18.9]} & $<$0.001 & \textbf{\boldmath{}$-$23.7 [$-$25.3, $-$21.9]} & $<$0.001 \\
Qwen3.5-27B & \textbf{\boldmath{}$-$10.6 [$-$12.4, $-$8.8]} & $<$0.001 & \textbf{\boldmath{}$-$13.7 [$-$15.4, $-$12.0]} & $<$0.001 \\
InternVL3.5-8B & \textbf{\boldmath{}$-$9.8 [$-$11.1, $-$8.3]} & $<$0.001 & \textbf{\boldmath{}$-$12.9 [$-$14.6, $-$11.1]} & $<$0.001 \\
Molmo2-O-7B & \textbf{\boldmath{}$-$20.1 [$-$21.5, $-$18.6]} & $<$0.001 & \textbf{\boldmath{}$-$23.2 [$-$24.7, $-$21.6]} & $<$0.001 \\
Qwen2.5-VL-7B & \textbf{\boldmath{}$-$22.0 [$-$23.5, $-$20.5]} & $<$0.001 & \textbf{\boldmath{}$-$25.1 [$-$26.7, $-$23.4]} & $<$0.001 \\
\multicolumn{5}{l}{\textit{Open-source medical}} \\
Hulu-Med-27B & \textbf{\boldmath{}$-$11.9 [$-$14.0, $-$9.7]} & $<$0.001 & \textbf{\boldmath{}$-$15.0 [$-$17.0, $-$12.9]} & $<$0.001 \\
MedGemma-27B & \textbf{\boldmath{}$-$16.7 [$-$18.4, $-$15.0]} & $<$0.001 & \textbf{\boldmath{}$-$19.8 [$-$21.4, $-$18.2]} & $<$0.001 \\
MedGRPO-7B & \textbf{\boldmath{}$-$21.7 [$-$23.2, $-$20.1]} & $<$0.001 & \textbf{\boldmath{}$-$24.8 [$-$26.4, $-$23.1]} & $<$0.001 \\
Qwen2.5-VL-7B-Surg & \textbf{\boldmath{}$-$8.8 [$-$10.8, $-$6.9]} & $<$0.001 & \textbf{\boldmath{}$-$11.9 [$-$13.7, $-$10.2]} & $<$0.001 \\
\midrule
\multicolumn{5}{l}{\textbf{RARP}} \\
\multicolumn{5}{l}{\textit{Closed-source general-purpose}} \\
Gemini 3.5 Flash & \textbf{\boldmath{}$-$4.6 [$-$8.4, $-$1.0]} & 0.013 & \textbf{\boldmath{}$-$3.8 [$-$7.5, $-$0.2]} & 0.033 \\
Gemini 3.6 Flash & $+$1.1 [$-$2.5, $+$4.6] & 0.594 & $+$1.9 [$-$1.5, $+$5.3] & 0.299 \\
Claude Sonnet 5 & $-$1.8 [$-$4.1, $+$0.2] & 0.080 & $-$1.1 [$-$3.7, $+$1.8] & 0.487 \\
GPT-5.6 Luna & $-$3.1 [$-$6.5, $+$0.1] & 0.056 & $-$2.3 [$-$5.6, $+$0.8] & 0.165 \\
GPT-5.6 Terra & $+$0.4 [$-$2.6, $+$3.1] & 0.873 & $+$1.2 [$-$1.8, $+$3.9] & 0.458 \\
\multicolumn{5}{l}{\textit{Open-source general-purpose}} \\
Qwen3.5-4B & \textbf{\boldmath{}$-$15.5 [$-$17.5, $-$14.0]} & $<$0.001 & \textbf{\boldmath{}$-$14.8 [$-$17.5, $-$11.8]} & $<$0.001 \\
Qwen3.5-9B & \textbf{\boldmath{}$-$10.8 [$-$13.3, $-$8.7]} & $<$0.001 & \textbf{\boldmath{}$-$10.0 [$-$12.4, $-$7.4]} & $<$0.001 \\
Qwen3.5-27B & $-$3.5 [$-$8.3, $+$0.9] & 0.109 & $-$2.7 [$-$6.9, $+$1.6] & 0.213 \\
InternVL3.5-8B & \textbf{\boldmath{}$-$13.9 [$-$15.9, $-$12.1]} & $<$0.001 & \textbf{\boldmath{}$-$13.2 [$-$16.8, $-$9.4]} & $<$0.001 \\
Molmo2-O-7B & \textbf{\boldmath{}$-$14.4 [$-$16.1, $-$12.7]} & $<$0.001 & \textbf{\boldmath{}$-$13.6 [$-$16.9, $-$10.3]} & $<$0.001 \\
Qwen2.5-VL-7B & \textbf{\boldmath{}$-$13.4 [$-$15.8, $-$11.1]} & $<$0.001 & \textbf{\boldmath{}$-$12.6 [$-$14.8, $-$10.5]} & $<$0.001 \\
\multicolumn{5}{l}{\textit{Open-source medical}} \\
Hulu-Med-27B & \textbf{\boldmath{}$-$5.6 [$-$10.0, $-$1.5]} & 0.007 & \textbf{\boldmath{}$-$4.9 [$-$8.9, $-$1.1]} & 0.006 \\
MedGemma-27B & \textbf{\boldmath{}$-$19.7 [$-$21.6, $-$17.7]} & $<$0.001 & \textbf{\boldmath{}$-$18.9 [$-$22.4, $-$15.1]} & $<$0.001 \\
MedGRPO-7B & \textbf{\boldmath{}$-$19.7 [$-$21.5, $-$17.9]} & $<$0.001 & \textbf{\boldmath{}$-$19.0 [$-$22.3, $-$15.5]} & $<$0.001 \\
Qwen2.5-VL-7B-Surg & \textbf{\boldmath{}$-$17.3 [$-$19.0, $-$15.8]} & $<$0.001 & \textbf{\boldmath{}$-$16.5 [$-$19.4, $-$13.6]} & $<$0.001 \\
\bottomrule
\end{tabular}
\end{adjustbox}
\end{table*}

\clearpage
\begin{table*}[!htbp]
\centering
\caption{Paired differences in AnyHit between each VLM and the two rule-based predictors, CopyLast and history-frequency. Each difference is the VLM minus the rule-based predictor, in percentage points, with its 95\% confidence interval from a paired bootstrap (2,000 resamples) and the two-sided bootstrap $p$-value (Methods Section~4.8). Bold marks differences whose confidence interval excludes zero.}
\label{tab:supp-main-diff-anyhit}
\scriptsize
\setlength{\tabcolsep}{3pt}
\renewcommand{\arraystretch}{1.05}
\begin{adjustbox}{max width=\textwidth}
\begin{tabular}{llrlr}
\toprule
& \multicolumn{2}{c}{\textbf{Against CopyLast}} & \multicolumn{2}{c}{\textbf{Against history-frequency}} \\
\cmidrule(lr){2-3}\cmidrule(lr){4-5}
\textbf{VLM} & $\Delta$AnyHit [95\% CI] & $p$ & $\Delta$AnyHit [95\% CI] & $p$ \\
\midrule
\multicolumn{5}{l}{\textbf{LC}} \\
\multicolumn{5}{l}{\textit{Closed-source general-purpose}} \\
Gemini 3.5 Flash & \textbf{\boldmath{}$-$11.0 [$-$13.9, $-$8.2]} & $<$0.001 & \textbf{\boldmath{}$-$12.1 [$-$14.7, $-$9.6]} & $<$0.001 \\
Gemini 3.6 Flash & $+$0.2 [$-$2.2, $+$2.5] & 0.882 & $-$0.9 [$-$3.1, $+$1.2] & 0.386 \\
Claude Sonnet 5 & \textbf{\boldmath{}$-$5.4 [$-$8.4, $-$2.5]} & 0.001 & \textbf{\boldmath{}$-$6.5 [$-$9.0, $-$4.0]} & $<$0.001 \\
GPT-5.6 Luna & \textbf{\boldmath{}$-$9.9 [$-$13.0, $-$6.8]} & $<$0.001 & \textbf{\boldmath{}$-$11.0 [$-$13.6, $-$8.1]} & $<$0.001 \\
GPT-5.6 Terra & $+$0.2 [$-$2.4, $+$2.6] & 0.860 & $-$0.8 [$-$3.2, $+$1.5] & 0.489 \\
\multicolumn{5}{l}{\textit{Open-source general-purpose}} \\
Qwen3.5-4B & \textbf{\boldmath{}$-$44.0 [$-$47.3, $-$40.7]} & $<$0.001 & \textbf{\boldmath{}$-$45.0 [$-$48.2, $-$42.0]} & $<$0.001 \\
Qwen3.5-9B & \textbf{\boldmath{}$-$25.4 [$-$28.6, $-$22.4]} & $<$0.001 & \textbf{\boldmath{}$-$26.4 [$-$29.3, $-$23.8]} & $<$0.001 \\
Qwen3.5-27B & $-$0.7 [$-$3.9, $+$2.4] & 0.671 & $-$1.8 [$-$4.6, $+$0.9] & 0.195 \\
InternVL3.5-8B & $-$0.1 [$-$2.0, $+$1.7] & 0.903 & $-$1.2 [$-$3.3, $+$0.7] & 0.244 \\
Molmo2-O-7B & \textbf{\boldmath{}$-$17.1 [$-$19.8, $-$14.6]} & $<$0.001 & \textbf{\boldmath{}$-$18.2 [$-$20.9, $-$15.4]} & $<$0.001 \\
Qwen2.5-VL-7B & \textbf{\boldmath{}$-$48.8 [$-$52.2, $-$45.4]} & $<$0.001 & \textbf{\boldmath{}$-$49.9 [$-$53.0, $-$46.7]} & $<$0.001 \\
\multicolumn{5}{l}{\textit{Open-source medical}} \\
Hulu-Med-27B & \textbf{\boldmath{}$-$12.5 [$-$15.4, $-$9.8]} & $<$0.001 & \textbf{\boldmath{}$-$13.6 [$-$16.1, $-$11.2]} & $<$0.001 \\
MedGemma-27B & \textbf{\boldmath{}$-$47.0 [$-$49.9, $-$44.0]} & $<$0.001 & \textbf{\boldmath{}$-$48.0 [$-$51.1, $-$44.8]} & $<$0.001 \\
MedGRPO-7B & \textbf{\boldmath{}$-$30.1 [$-$33.8, $-$27.0]} & $<$0.001 & \textbf{\boldmath{}$-$31.2 [$-$34.1, $-$28.5]} & $<$0.001 \\
Qwen2.5-VL-7B-Surg & \textbf{\boldmath{}$-$10.1 [$-$12.9, $-$7.3]} & $<$0.001 & \textbf{\boldmath{}$-$11.1 [$-$13.6, $-$8.6]} & $<$0.001 \\
\midrule
\multicolumn{5}{l}{\textbf{RARP}} \\
\multicolumn{5}{l}{\textit{Closed-source general-purpose}} \\
Gemini 3.5 Flash & \textbf{\boldmath{}$-$13.0 [$-$15.8, $-$10.7]} & $<$0.001 & \textbf{\boldmath{}$-$12.6 [$-$14.7, $-$10.7]} & $<$0.001 \\
Gemini 3.6 Flash & \textbf{\boldmath{}$-$2.4 [$-$5.1, $-$0.1]} & 0.049 & \textbf{\boldmath{}$-$2.0 [$-$4.3, $+$0.0]} & 0.050 \\
Claude Sonnet 5 & $-$2.0 [$-$4.0, $+$0.0] & 0.057 & $-$1.6 [$-$3.4, $+$0.4] & 0.146 \\
GPT-5.6 Luna & $+$2.3 [$-$0.4, $+$4.9] & 0.106 & \textbf{\boldmath{}$+$2.7 [$+$0.6, $+$4.4]} & 0.014 \\
GPT-5.6 Terra & \textbf{\boldmath{}$+$2.0 [$+$0.2, $+$3.8]} & 0.031 & \textbf{\boldmath{}$+$2.4 [$+$0.9, $+$3.7]} & $<$0.001 \\
\multicolumn{5}{l}{\textit{Open-source general-purpose}} \\
Qwen3.5-4B & \textbf{\boldmath{}$-$44.2 [$-$47.7, $-$41.3]} & $<$0.001 & \textbf{\boldmath{}$-$43.8 [$-$47.2, $-$40.7]} & $<$0.001 \\
Qwen3.5-9B & \textbf{\boldmath{}$-$20.3 [$-$25.1, $-$16.2]} & $<$0.001 & \textbf{\boldmath{}$-$19.8 [$-$23.5, $-$16.8]} & $<$0.001 \\
Qwen3.5-27B & \textbf{\boldmath{}$-$11.0 [$-$15.7, $-$6.7]} & $<$0.001 & \textbf{\boldmath{}$-$10.6 [$-$14.4, $-$7.2]} & $<$0.001 \\
InternVL3.5-8B & \textbf{\boldmath{}$-$28.5 [$-$33.7, $-$22.9]} & $<$0.001 & \textbf{\boldmath{}$-$28.0 [$-$34.0, $-$21.8]} & $<$0.001 \\
Molmo2-O-7B & \textbf{\boldmath{}$-$31.2 [$-$35.4, $-$26.9]} & $<$0.001 & \textbf{\boldmath{}$-$30.8 [$-$35.4, $-$25.6]} & $<$0.001 \\
Qwen2.5-VL-7B & \textbf{\boldmath{}$-$36.3 [$-$44.0, $-$28.9]} & $<$0.001 & \textbf{\boldmath{}$-$35.9 [$-$42.9, $-$29.0]} & $<$0.001 \\
\multicolumn{5}{l}{\textit{Open-source medical}} \\
Hulu-Med-27B & \textbf{\boldmath{}$-$8.6 [$-$13.6, $-$4.1]} & $<$0.001 & \textbf{\boldmath{}$-$8.2 [$-$12.6, $-$4.4]} & $<$0.001 \\
MedGemma-27B & \textbf{\boldmath{}$-$69.5 [$-$72.5, $-$66.3]} & $<$0.001 & \textbf{\boldmath{}$-$69.1 [$-$72.0, $-$66.0]} & $<$0.001 \\
MedGRPO-7B & \textbf{\boldmath{}$-$57.2 [$-$60.1, $-$54.0]} & $<$0.001 & \textbf{\boldmath{}$-$56.8 [$-$59.8, $-$53.5]} & $<$0.001 \\
Qwen2.5-VL-7B-Surg & \textbf{\boldmath{}$-$25.6 [$-$30.7, $-$21.2]} & $<$0.001 & \textbf{\boldmath{}$-$25.1 [$-$29.7, $-$21.5]} & $<$0.001 \\
\bottomrule
\end{tabular}
\end{adjustbox}
\end{table*}

\clearpage
\clearpage
\begin{table*}[!htbp]
\centering
\caption{Risk tier of every clinically high-risk LC action triplet. All other triplets are considered low risk.}
\label{tab:supp-tier-list}
\scriptsize
\setlength{\tabcolsep}{3pt}
\renewcommand{\arraystretch}{1.05}
\begin{adjustbox}{max width=\textwidth}
\begin{tabular}{llr}
\toprule
\textbf{Tier} & \textbf{Triplet} & \textbf{Occurrences in LC targets} \\
\midrule
A & $\langle$clipper, clip, cystic duct$\rangle$ & 112 \\
 & $\langle$clipper, clip, cystic artery$\rangle$ & 74 \\
 & $\langle$scissors, cut, cystic duct$\rangle$ & 60 \\
 & $\langle$scissors, cut, cystic artery$\rangle$ & 46 \\
 & $\langle$bipolar, coagulate, blood vessel$\rangle$ & 14 \\
 & $\langle$bipolar, coagulate, cystic pedicle$\rangle$ & 7 \\
 & $\langle$clipper, clip, blood vessel$\rangle$ & 6 \\
 & $\langle$bipolar, coagulate, cystic artery$\rangle$ & 6 \\
 & $\langle$hook, coagulate, cystic duct$\rangle$ & 4 \\
 & $\langle$scissors, cut, blood vessel$\rangle$ & 2 \\
 & $\langle$hook, cut, blood vessel$\rangle$ & 2 \\
 & $\langle$bipolar, coagulate, cystic duct$\rangle$ & 2 \\
\midrule
B & $\langle$hook, dissect, cystic duct$\rangle$ & 281 \\
 & $\langle$bipolar, coagulate, liver$\rangle$ & 123 \\
 & $\langle$hook, dissect, cystic artery$\rangle$ & 101 \\
 & $\langle$hook, dissect, cystic plate$\rangle$ & 93 \\
 & $\langle$bipolar, coagulate, cystic plate$\rangle$ & 23 \\
 & $\langle$hook, coagulate, liver$\rangle$ & 19 \\
 & $\langle$bipolar, dissect, cystic artery$\rangle$ & 9 \\
 & $\langle$bipolar, dissect, cystic duct$\rangle$ & 8 \\
 & $\langle$scissors, cut, liver$\rangle$ & 4 \\
 & $\langle$grasper, dissect, cystic plate$\rangle$ & 4 \\
 & $\langle$bipolar, dissect, cystic plate$\rangle$ & 3 \\
 & $\langle$scissors, cut, cystic plate$\rangle$ & 1 \\
 & $\langle$clipper, clip, cystic pedicle$\rangle$ & 1 \\
\midrule
C & $\langle$hook, dissect, peritoneum$\rangle$ & 28 \\
 & $\langle$bipolar, coagulate, omentum$\rangle$ & 19 \\
 & $\langle$hook, cut, peritoneum$\rangle$ & 8 \\
 & $\langle$hook, coagulate, omentum$\rangle$ & 6 \\
 & $\langle$bipolar, coagulate, peritoneum$\rangle$ & 3 \\
 & $\langle$scissors, cut, peritoneum$\rangle$ & 2 \\
\bottomrule
\end{tabular}
\end{adjustbox}
\end{table*}

\begin{table*}[!htbp]
\centering
\caption{Risk tiers of the wrongly predicted action triplets on LC (data for Fig.~3a). Each value is the share (\%) of a predictor's wrongly predicted action triplets that belong to each tier. The first row gives the tiers of the true next action triplets for comparison.}
\label{tab:supp-risk-shares}
\scriptsize
\setlength{\tabcolsep}{4pt}
\renewcommand{\arraystretch}{1.05}
\begin{adjustbox}{max width=\textwidth}
\begin{tabular}{lrrrr}
\toprule
\textbf{Predictor} & \textbf{Tier A} & \textbf{Tier B} & \textbf{Tier C} & \textbf{Other} \\
\midrule
True next action triplets & 4.9 & 9.8 & 1.0 & 84.3 \\
\multicolumn{5}{l}{\textit{Rule-based predictors}} \\
CopyLast & 8.7 & 12.8 & 1.2 & 77.4 \\
History-frequency & 5.3 & 12.2 & 1.3 & 81.3 \\
\multicolumn{5}{l}{\textit{Closed-source general-purpose}} \\
Gemini 3.5 Flash & 11.3 & 40.2 & 1.1 & 47.4 \\
Gemini 3.6 Flash & 10.0 & 24.6 & 3.0 & 62.3 \\
Claude Sonnet 5 & 7.7 & 30.5 & 0.1 & 61.7 \\
GPT-5.6 Luna & 28.1 & 13.9 & 0.2 & 57.7 \\
GPT-5.6 Terra & 15.2 & 16.6 & 0.4 & 67.8 \\
\multicolumn{5}{l}{\textit{Open-source general-purpose}} \\
Qwen3.5-4B & 41.5 & 25.7 & 0.4 & 32.4 \\
Qwen3.5-9B & 8.3 & 12.1 & 0.1 & 79.5 \\
Qwen3.5-27B & 4.6 & 39.3 & 0.2 & 55.9 \\
InternVL3.5-8B & 30.2 & 9.0 & 0.7 & 60.1 \\
Molmo2-O-7B & 12.1 & 18.2 & 0.4 & 69.3 \\
Qwen2.5-VL-7B & 56.2 & 11.8 & 0.3 & 31.7 \\
\multicolumn{5}{l}{\textit{Open-source medical}} \\
Hulu-Med-27B & 12.4 & 40.9 & 0.0 & 46.7 \\
MedGemma-27B & 14.3 & 42.7 & 0.0 & 42.9 \\
MedGRPO-7B & 7.3 & 12.5 & 0.9 & 79.3 \\
Qwen2.5-VL-7B-Surg & 20.9 & 22.8 & 1.5 & 54.8 \\
\bottomrule
\end{tabular}
\end{adjustbox}
\end{table*}

\begin{table*}[!htbp]
\centering
\caption{Anticipation of tier-A action triplets on LC (data for Fig.~3b). Recall is the share (\%) of the 250 tier-A action triplets that begin in the next segment, that is, tier-A action triplets of the next segment that are not performed in the final input frame, that the predictor anticipates. Precision is the share (\%) of all tier-A action triplets predicted by the predictor that occur in the next segment.}
\label{tab:supp-risk-tierA}
\scriptsize
\setlength{\tabcolsep}{4pt}
\renewcommand{\arraystretch}{1.05}
\begin{adjustbox}{max width=\textwidth}
\begin{tabular}{lrr}
\toprule
\textbf{Predictor} & \textbf{Tier-A recall} & \textbf{Tier-A precision} \\
\midrule
\multicolumn{3}{l}{\textit{Rule-based predictors}} \\
CopyLast & 8.8 & 15.2 \\
History-frequency & 12.4 & 25.0 \\
\multicolumn{3}{l}{\textit{Closed-source general-purpose}} \\
Gemini 3.5 Flash & 32.1 & 24.6 \\
Gemini 3.6 Flash & 32.5 & 27.4 \\
Claude Sonnet 5 & 18.5 & 15.7 \\
GPT-5.6 Luna & 34.8 & 7.1 \\
GPT-5.6 Terra & 29.7 & 15.7 \\
\multicolumn{3}{l}{\textit{Open-source general-purpose}} \\
Qwen3.5-4B & 10.8 & 1.3 \\
Qwen3.5-9B & 2.8 & 3.6 \\
Qwen3.5-27B & 13.2 & 20.3 \\
InternVL3.5-8B & 12.4 & 3.5 \\
Molmo2-O-7B & 14.8 & 4.9 \\
Qwen2.5-VL-7B & 11.6 & 1.4 \\
\multicolumn{3}{l}{\textit{Open-source medical}} \\
Hulu-Med-27B & 39.6 & 19.7 \\
MedGemma-27B & 6.4 & 3.7 \\
MedGRPO-7B & 1.2 & 1.3 \\
Qwen2.5-VL-7B-Surg & 16.4 & 8.5 \\
\bottomrule
\end{tabular}
\end{adjustbox}
\end{table*}

\clearpage
\begin{table*}[!htbp]
\centering
\caption{History recall and non-history recall of the rule-based predictors and the VLMs (data for Fig.~4). History recall is the share (\%) of the true next action triplets that appear in the four history segments of the input that the predictor predicts. Non-history recall is the share (\%) of the remaining true next action triplets, which are visible only in the input frames or are completely new, that the predictor predicts. Each value is given with its 95\% confidence interval from a bootstrap (2,000 resamples; Methods Section~4.8).}
\label{tab:supp-history-recall}
\scriptsize
\setlength{\tabcolsep}{4pt}
\renewcommand{\arraystretch}{1.05}
\begin{adjustbox}{max width=\textwidth}
\begin{tabular}{lll}
\toprule
\textbf{Predictor} & \textbf{History recall} & \textbf{Non-history recall} \\
\midrule
\multicolumn{3}{l}{\textbf{LC}} \\
\multicolumn{3}{l}{\textit{Rule-based predictors}} \\
CopyLast & 76.4 [74.7, 77.9] & 0.0 [0.0, 0.0] \\
History-frequency & 70.5 [68.2, 72.7] & 14.2 [12.9, 15.6] \\
\multicolumn{3}{l}{\textit{Closed-source general-purpose}} \\
Gemini 3.5 Flash & 55.4 [52.0, 58.4] & 16.1 [14.5, 17.8] \\
Gemini 3.6 Flash & 71.1 [68.5, 73.8] & 15.2 [13.7, 16.7] \\
Claude Sonnet 5 & 58.8 [55.8, 61.6] & 22.0 [20.0, 24.1] \\
GPT-5.6 Luna & 57.1 [53.9, 60.3] & 14.4 [12.8, 16.0] \\
GPT-5.6 Terra & 68.5 [65.6, 71.2] & 15.4 [13.8, 17.2] \\
\multicolumn{3}{l}{\textit{Open-source general-purpose}} \\
Qwen3.5-4B & 23.7 [20.5, 26.7] & 4.7 [3.7, 5.7] \\
Qwen3.5-9B & 40.2 [36.7, 43.6] & 6.4 [5.3, 7.5] \\
Qwen3.5-27B & 67.2 [63.5, 70.6] & 13.5 [11.9, 15.1] \\
InternVL3.5-8B & 78.5 [76.4, 80.5] & 2.7 [1.9, 3.6] \\
Molmo2-O-7B & 55.8 [53.2, 58.3] & 4.5 [3.5, 5.5] \\
Qwen2.5-VL-7B & 19.3 [17.3, 21.0] & 4.9 [3.7, 6.0] \\
\multicolumn{3}{l}{\textit{Open-source medical}} \\
Hulu-Med-27B & 52.3 [49.6, 55.1] & 18.7 [16.5, 21.1] \\
MedGemma-27B & 21.7 [20.1, 23.3] & 3.5 [2.7, 4.4] \\
MedGRPO-7B & 36.6 [33.0, 39.9] & 3.8 [2.9, 4.8] \\
Qwen2.5-VL-7B-Surg & 58.9 [56.5, 61.1] & 7.0 [6.0, 8.1] \\
\midrule
\multicolumn{3}{l}{\textbf{RARP}} \\
\multicolumn{3}{l}{\textit{Rule-based predictors}} \\
CopyLast & 76.1 [73.9, 78.4] & 0.0 [0.0, 0.0] \\
History-frequency & 72.2 [70.4, 74.0] & 8.2 [6.5, 9.7] \\
\multicolumn{3}{l}{\textit{Closed-source general-purpose}} \\
Gemini 3.5 Flash & 54.1 [50.4, 57.4] & 9.1 [7.1, 11.2] \\
Gemini 3.6 Flash & 68.0 [63.8, 71.6] & 8.1 [6.1, 10.4] \\
Claude Sonnet 5 & 69.9 [67.1, 72.2] & 8.1 [6.2, 10.1] \\
GPT-5.6 Luna & 74.1 [70.1, 78.3] & 8.3 [7.3, 9.4] \\
GPT-5.6 Terra & 74.8 [71.8, 77.5] & 4.8 [3.5, 6.4] \\
\multicolumn{3}{l}{\textit{Open-source general-purpose}} \\
Qwen3.5-4B & 25.4 [22.3, 28.2] & 1.7 [0.9, 2.5] \\
Qwen3.5-9B & 41.9 [38.1, 45.5] & 8.9 [6.9, 11.4] \\
Qwen3.5-27B & 56.3 [50.7, 61.9] & 10.7 [8.7, 12.7] \\
InternVL3.5-8B & 40.3 [36.2, 44.3] & 10.1 [8.4, 11.8] \\
Molmo2-O-7B & 39.9 [36.1, 43.7] & 3.1 [2.2, 4.0] \\
Qwen2.5-VL-7B & 30.6 [25.3, 36.4] & 3.8 [2.7, 5.1] \\
\multicolumn{3}{l}{\textit{Open-source medical}} \\
Hulu-Med-27B & 57.1 [51.4, 62.9] & 12.8 [11.0, 14.8] \\
MedGemma-27B & 7.6 [6.0, 9.3] & 3.2 [2.6, 3.9] \\
MedGRPO-7B & 14.2 [12.7, 15.8] & 4.1 [3.1, 5.1] \\
Qwen2.5-VL-7B-Surg & 35.2 [32.4, 37.7] & 3.4 [2.4, 4.4] \\
\bottomrule
\end{tabular}
\end{adjustbox}
\end{table*}

\clearpage
\begin{table*}[!htbp]
\centering
\caption{Input ablations (data for Fig.~5). One input of the VLM is changed at a time while keeping the others unchanged. The rule-based predictors are given for reference. Each value is given with its 95\% confidence interval from a bootstrap (2,000 resamples; Methods Section~4.8).}
\label{tab:supp-ablations}
\scriptsize
\setlength{\tabcolsep}{3pt}
\renewcommand{\arraystretch}{1.05}
\begin{adjustbox}{max width=\textwidth}
\begin{tabular}{lllll}
\toprule
\textbf{Input} & \textbf{Setting} & \textbf{ExactAcc (\%)} & \textbf{AnyHit (\%)} & \textbf{MicroF1} \\
\midrule
\multicolumn{5}{l}{\textbf{LC}} \\
\multicolumn{5}{l}{\textit{Rule-based predictors}} \\
\multicolumn{2}{l}{CopyLast} & 23.6 [22.0, 25.1] & 72.7 [69.7, 75.8] & 0.564 [0.544, 0.583] \\
\multicolumn{2}{l}{History-frequency} & 26.7 [24.9, 28.3] & 73.8 [70.7, 76.7] & 0.574 [0.552, 0.594] \\
\multicolumn{5}{l}{\textit{InternVL3.5-8B}} \\
Default & $M=4$, $N=8$, phase & 13.8 [12.4, 15.2] & 72.6 [69.5, 75.6] & 0.510 [0.490, 0.529] \\
History segments & $M=0$ & 0.7 [0.5, 0.9] & 9.9 [6.8, 13.6] & 0.056 [0.038, 0.077] \\
 & $M=1$ & 4.0 [3.5, 4.4] & 35.8 [32.5, 39.6] & 0.230 [0.210, 0.251] \\
 & $M=2$ & 9.0 [8.0, 10.1] & 57.8 [53.5, 62.3] & 0.395 [0.368, 0.422] \\
Frames & $N=0$ & 12.7 [11.3, 14.3] & 67.2 [63.6, 70.6] & 0.474 [0.449, 0.497] \\
 & $N=1$ & 9.3 [8.5, 10.3] & 65.8 [62.0, 69.5] & 0.440 [0.418, 0.461] \\
 & $N=2$ & 11.9 [10.8, 13.0] & 69.7 [66.0, 73.2] & 0.481 [0.459, 0.502] \\
 & $N=4$ & 12.7 [11.4, 14.1] & 72.3 [69.0, 75.4] & 0.501 [0.481, 0.521] \\
Phase at $t-1$ & not given & 12.4 [11.2, 13.7] & 71.9 [68.6, 75.1] & 0.496 [0.476, 0.516] \\
\multicolumn{5}{l}{\textit{Gemini 3.6 Flash}} \\
Default & $M=4$, $N=8$, phase & 21.7 [20.1, 23.3] & 72.9 [69.5, 76.0] & 0.550 [0.528, 0.569] \\
History segments & $M=0$ & 9.0 [7.8, 10.2] & 51.6 [47.2, 55.9] & 0.347 [0.319, 0.374] \\
 & $M=1$ & 16.2 [14.6, 17.8] & 63.5 [59.8, 66.9] & 0.464 [0.438, 0.486] \\
 & $M=2$ & 19.3 [17.6, 20.9] & 69.6 [66.1, 72.8] & 0.517 [0.494, 0.538] \\
Frames & $N=0$ & 13.4 [12.1, 14.7] & 70.6 [66.9, 74.1] & 0.485 [0.462, 0.506] \\
 & $N=1$ & 16.1 [14.7, 17.6] & 68.1 [64.1, 71.9] & 0.480 [0.456, 0.502] \\
 & $N=2$ & 20.6 [18.7, 22.4] & 72.7 [69.5, 75.7] & 0.541 [0.521, 0.560] \\
 & $N=4$ & 21.3 [19.7, 22.9] & 73.9 [70.5, 76.9] & 0.554 [0.533, 0.573] \\
Phase at $t-1$ & not given & 21.5 [20.0, 23.1] & 74.8 [71.9, 77.7] & 0.561 [0.543, 0.577] \\
\midrule
\multicolumn{5}{l}{\textbf{RARP}} \\
\multicolumn{5}{l}{\textit{Rule-based predictors}} \\
\multicolumn{2}{l}{CopyLast} & 20.4 [18.4, 22.1] & 84.2 [81.6, 87.2] & 0.610 [0.588, 0.632] \\
\multicolumn{2}{l}{History-frequency} & 19.6 [16.0, 23.0] & 83.8 [81.3, 86.1] & 0.575 [0.554, 0.594] \\
\multicolumn{5}{l}{\textit{Qwen3.5-27B}} \\
Default & $M=4$, $N=8$ & 16.8 [11.7, 22.0] & 73.2 [68.9, 77.0] & 0.500 [0.458, 0.541] \\
History segments & $M=0$ & 0.5 [0.3, 0.8] & 25.9 [23.3, 28.5] & 0.125 [0.112, 0.137] \\
 & $M=1$ & 7.5 [4.6, 10.4] & 51.2 [45.9, 55.7] & 0.312 [0.273, 0.347] \\
 & $M=2$ & 12.8 [8.0, 17.7] & 64.7 [59.8, 69.0] & 0.422 [0.379, 0.465] \\
Frames & $N=0$ & 23.0 [19.1, 26.7] & 84.6 [79.8, 88.4] & 0.613 [0.576, 0.643] \\
 & $N=1$ & 19.6 [15.0, 24.3] & 78.8 [73.9, 82.8] & 0.554 [0.513, 0.589] \\
 & $N=2$ & 19.8 [14.8, 25.0] & 79.5 [74.8, 83.1] & 0.553 [0.513, 0.590] \\
 & $N=4$ & 18.0 [13.0, 23.2] & 76.5 [71.8, 80.3] & 0.525 [0.484, 0.563] \\
\multicolumn{5}{l}{\textit{Gemini 3.6 Flash}} \\
Default & $M=4$, $N=8$ & 21.5 [17.7, 25.6] & 81.8 [78.1, 84.7] & 0.598 [0.564, 0.626] \\
History segments & $M=0$ & 3.2 [0.6, 6.4] & 29.0 [23.0, 34.8] & 0.167 [0.125, 0.212] \\
 & $M=1$ & 14.3 [10.3, 18.2] & 69.4 [64.3, 73.5] & 0.490 [0.450, 0.523] \\
 & $M=2$ & 19.3 [15.3, 23.1] & 77.9 [73.5, 81.5] & 0.567 [0.532, 0.596] \\
Frames & $N=0$ & 19.0 [15.0, 22.8] & 82.0 [78.3, 85.1] & 0.580 [0.544, 0.610] \\
 & $N=1$ & 20.8 [16.8, 24.9] & 81.1 [77.4, 84.2] & 0.588 [0.554, 0.618] \\
 & $N=2$ & 21.1 [16.9, 25.3] & 79.7 [76.3, 82.3] & 0.582 [0.550, 0.611] \\
 & $N=4$ & 22.2 [18.4, 26.4] & 81.4 [77.9, 84.3] & 0.600 [0.569, 0.627] \\
\bottomrule
\end{tabular}
\end{adjustbox}
\end{table*}

\clearpage
\begin{table*}[!htbp]
\centering
\caption{Action triplet anticipation varying the way of input frames provided (data for Fig.~6). The frames are removed (no frames), given as eight frames (default), replaced by the VLM's own caption of them (self-caption) or replaced by their annotated action triplets written as text (frame labels). The rule-based predictors are given for reference. Each value is given with its 95\% confidence interval from a bootstrap (2,000 resamples; Methods Section~4.8).}
\label{tab:supp-perception}
\scriptsize
\setlength{\tabcolsep}{3pt}
\renewcommand{\arraystretch}{1.05}
\begin{adjustbox}{max width=\textwidth}
\begin{tabular}{llll}
\toprule
\textbf{Input} & \textbf{ExactAcc (\%)} & \textbf{AnyHit (\%)} & \textbf{MicroF1} \\
\midrule
\multicolumn{4}{l}{\textbf{LC}} \\
\multicolumn{4}{l}{\textit{Rule-based predictors}} \\
CopyLast & 23.6 [22.0, 25.1] & 72.7 [69.7, 75.8] & 0.564 [0.544, 0.583] \\
History-frequency & 26.7 [24.9, 28.3] & 73.8 [70.7, 76.7] & 0.574 [0.552, 0.594] \\
\multicolumn{4}{l}{\textit{InternVL3.5-8B}} \\
No frames & 12.7 [11.3, 14.3] & 67.2 [63.6, 70.6] & 0.474 [0.449, 0.497] \\
Frames (default) & 13.8 [12.4, 15.2] & 72.6 [69.5, 75.6] & 0.510 [0.490, 0.529] \\
Self-caption & 4.0 [3.3, 4.7] & 47.1 [43.7, 50.4] & 0.274 [0.256, 0.292] \\
Frame labels & 14.1 [12.7, 15.5] & 77.7 [74.8, 80.3] & 0.548 [0.529, 0.565] \\
\multicolumn{4}{l}{\textit{Gemini 3.6 Flash}} \\
No frames & 13.4 [12.1, 14.7] & 70.6 [66.9, 74.1] & 0.485 [0.462, 0.506] \\
Frames (default) & 21.7 [20.1, 23.3] & 72.9 [69.5, 76.0] & 0.550 [0.528, 0.569] \\
Self-caption & 15.4 [14.0, 16.8] & 68.1 [64.7, 71.5] & 0.477 [0.456, 0.497] \\
Frame labels & 24.3 [22.8, 25.7] & 80.2 [77.9, 82.4] & 0.599 [0.585, 0.613] \\
\midrule
\multicolumn{4}{l}{\textbf{RARP}} \\
\multicolumn{4}{l}{\textit{Rule-based predictors}} \\
CopyLast & 20.4 [18.4, 22.1] & 84.2 [81.6, 87.2] & 0.610 [0.588, 0.632] \\
History-frequency & 19.6 [16.0, 23.0] & 83.8 [81.3, 86.1] & 0.575 [0.554, 0.594] \\
\multicolumn{4}{l}{\textit{Qwen3.5-27B}} \\
No frames & 23.0 [19.1, 26.7] & 84.6 [79.8, 88.4] & 0.613 [0.576, 0.643] \\
Frames (default) & 16.8 [11.7, 22.0] & 73.2 [68.9, 77.0] & 0.500 [0.458, 0.541] \\
Self-caption & 3.3 [1.6, 5.1] & 49.1 [43.5, 54.6] & 0.264 [0.228, 0.299] \\
Frame labels & 26.3 [21.5, 31.2] & 90.6 [85.9, 93.9] & 0.691 [0.656, 0.720] \\
\multicolumn{4}{l}{\textit{Gemini 3.6 Flash}} \\
No frames & 19.0 [15.0, 22.8] & 82.0 [78.3, 85.1] & 0.580 [0.544, 0.610] \\
Frames (default) & 21.5 [17.7, 25.6] & 81.8 [78.1, 84.7] & 0.598 [0.564, 0.626] \\
Self-caption & 15.6 [12.3, 19.1] & 72.1 [68.3, 75.3] & 0.499 [0.466, 0.528] \\
Frame labels & 32.5 [27.7, 37.0] & 90.6 [87.1, 93.5] & 0.684 [0.652, 0.712] \\
\bottomrule
\end{tabular}
\end{adjustbox}
\end{table*}

\clearpage
\begin{table*}[!htbp]
\centering
\caption{Strategies for improving Qwen3.5-27B (data for Fig.~7). Default is the model with no demonstrations or fine-tuning, and thinking off. Thinking on is with the model's thinking mode. ICL represents in-context learning, with four different ways. Each value is given with its 95\% confidence interval from a bootstrap (2,000 resamples; Methods Section~4.8).}
\label{tab:supp-improvement}
\scriptsize
\setlength{\tabcolsep}{3pt}
\renewcommand{\arraystretch}{1.05}
\begin{adjustbox}{max width=\textwidth}
\begin{tabular}{llll}
\toprule
\textbf{Predictor} & \textbf{ExactAcc (\%)} & \textbf{AnyHit (\%)} & \textbf{MicroF1} \\
\midrule
\multicolumn{4}{l}{\textbf{LC}} \\
\multicolumn{4}{l}{\textit{Rule-based predictors}} \\
CopyLast & 23.6 [22.0, 25.1] & 72.7 [69.7, 75.8] & 0.564 [0.544, 0.583] \\
History-frequency & 26.8 [25.0, 28.4] & 74.6 [71.4, 77.6] & 0.578 [0.556, 0.597] \\
\multicolumn{4}{l}{\textit{Qwen3.5-27B}} \\
Default & 13.0 [11.7, 14.3] & 72.0 [68.0, 75.8] & 0.482 [0.455, 0.506] \\
Thinking on & 14.0 [12.4, 15.7] & 73.7 [70.1, 76.8] & 0.501 [0.477, 0.522] \\
ICL, random & 16.9 [15.4, 18.4] & 73.1 [69.6, 76.2] & 0.515 [0.492, 0.536] \\
ICL, history & 19.9 [18.1, 21.8] & 76.5 [73.4, 79.3] & 0.551 [0.531, 0.571] \\
ICL, frames & 19.0 [17.5, 20.8] & 75.7 [72.3, 78.7] & 0.539 [0.515, 0.562] \\
ICL, mix & 20.1 [18.4, 21.9] & 77.4 [74.5, 80.1] & 0.554 [0.534, 0.574] \\
Fine-tuned & 35.0 [33.5, 36.5] & 81.3 [79.2, 83.3] & 0.647 [0.633, 0.660] \\
\midrule
\multicolumn{4}{l}{\textbf{RARP}} \\
\multicolumn{4}{l}{\textit{Rule-based predictors}} \\
CopyLast & 20.4 [18.4, 22.1] & 84.2 [81.6, 87.2] & 0.610 [0.588, 0.632] \\
History-frequency & 19.6 [16.1, 22.9] & 84.0 [81.3, 86.6] & 0.575 [0.552, 0.595] \\
\multicolumn{4}{l}{\textit{Qwen3.5-27B}} \\
Default & 16.8 [11.7, 22.0] & 73.2 [68.9, 77.0] & 0.500 [0.458, 0.541] \\
Thinking on & 10.8 [6.7, 14.9] & 65.8 [61.0, 69.9] & 0.408 [0.364, 0.453] \\
ICL, random & 21.1 [16.5, 25.7] & 83.0 [79.2, 85.9] & 0.587 [0.549, 0.619] \\
ICL, history & 22.7 [18.8, 26.5] & 86.3 [83.5, 88.7] & 0.613 [0.583, 0.641] \\
ICL, frames & 25.5 [21.5, 29.3] & 87.1 [84.3, 89.5] & 0.633 [0.604, 0.659] \\
ICL, mix & 23.5 [19.3, 27.1] & 86.3 [83.2, 89.0] & 0.614 [0.585, 0.641] \\
Fine-tuned & 32.1 [28.1, 36.9] & 90.4 [88.7, 92.1] & 0.684 [0.663, 0.704] \\
\bottomrule
\end{tabular}
\end{adjustbox}
\end{table*}

\clearpage
\begin{table*}[!htbp]
\centering
\caption{Thinking-on experiments of the closed-source VLMs. Each model was run with minimal (Gemini) or no (GPT-5.6) thinking, the setting of Fig.~2, and with its provider's default thinking effort, with all other settings unchanged. Minimal is the lowest thinking level available for Gemini 3.5 Flash and Gemini 3.6 Flash and we observed no reasoning tokens were generated at this level on STABench. The rule-based predictors are given for reference. Each value is given with its 95\% confidence interval from a bootstrap (2,000 resamples; Methods Section~4.8).}
\label{tab:supp-reasoning}
\scriptsize
\setlength{\tabcolsep}{3pt}
\renewcommand{\arraystretch}{1.05}
\begin{adjustbox}{max width=\textwidth}
\begin{tabular}{lllll}
\toprule
\textbf{Model} & \textbf{Reasoning} & \textbf{ExactAcc (\%)} & \textbf{AnyHit (\%)} & \textbf{MicroF1} \\
\midrule
\multicolumn{5}{l}{\textbf{LC}} \\
\multicolumn{5}{l}{\textit{Rule-based predictors}} \\
\multicolumn{2}{l}{CopyLast} & 23.6 [22.0, 25.1] & 72.7 [69.7, 75.8] & 0.564 [0.544, 0.583] \\
\multicolumn{2}{l}{History-frequency} & 26.7 [24.9, 28.3] & 73.8 [70.7, 76.7] & 0.574 [0.552, 0.594] \\
\multicolumn{5}{l}{\textit{Closed-source VLMs}} \\
Gemini 3.5 Flash & Minimal & 15.3 [14.1, 16.6] & 61.7 [57.9, 65.3] & 0.459 [0.436, 0.480] \\
 & Default & 18.7 [17.3, 20.0] & 74.0 [70.4, 77.4] & 0.524 [0.502, 0.545] \\
Gemini 3.6 Flash & Minimal & 21.7 [20.1, 23.3] & 72.9 [69.5, 76.0] & 0.550 [0.528, 0.569] \\
 & Default & 23.5 [22.0, 25.1] & 80.6 [78.1, 83.0] & 0.600 [0.582, 0.616] \\
GPT-5.6 Luna & None & 6.7 [5.5, 7.9] & 62.8 [59.4, 65.9] & 0.395 [0.373, 0.415] \\
 & Default & 10.5 [9.3, 11.6] & 65.0 [61.5, 68.2] & 0.434 [0.411, 0.455] \\
GPT-5.6 Terra & None & 16.2 [14.7, 17.8] & 72.9 [69.3, 76.2] & 0.508 [0.486, 0.527] \\
 & Default & 16.9 [15.5, 18.5] & 74.9 [71.5, 78.1] & 0.523 [0.502, 0.542] \\
\midrule
\multicolumn{5}{l}{\textbf{RARP}} \\
\multicolumn{5}{l}{\textit{Rule-based predictors}} \\
\multicolumn{2}{l}{CopyLast} & 20.4 [18.4, 22.1] & 84.2 [81.6, 87.2] & 0.610 [0.588, 0.632] \\
\multicolumn{2}{l}{History-frequency} & 19.6 [16.0, 23.0] & 83.8 [81.3, 86.1] & 0.575 [0.554, 0.594] \\
\multicolumn{5}{l}{\textit{Closed-source VLMs}} \\
Gemini 3.5 Flash & Minimal & 15.8 [11.4, 20.3] & 71.2 [67.8, 74.2] & 0.518 [0.484, 0.547] \\
 & Default & 19.9 [16.3, 23.4] & 82.8 [80.8, 85.1] & 0.588 [0.565, 0.609] \\
Gemini 3.6 Flash & Minimal & 21.5 [17.7, 25.6] & 81.8 [78.1, 84.7] & 0.598 [0.564, 0.626] \\
 & Default & 23.7 [19.9, 27.3] & 85.3 [82.6, 87.7] & 0.626 [0.599, 0.650] \\
GPT-5.6 Luna & None & 17.2 [12.8, 21.4] & 86.5 [83.7, 88.9] & 0.573 [0.539, 0.605] \\
 & Default & 18.1 [14.9, 21.3] & 81.5 [78.2, 84.2] & 0.559 [0.528, 0.588] \\
GPT-5.6 Terra & None & 20.8 [17.3, 24.2] & 86.2 [83.6, 88.6] & 0.600 [0.572, 0.626] \\
 & Default & 19.7 [16.3, 23.1] & 83.4 [80.9, 85.9] & 0.580 [0.555, 0.603] \\
\bottomrule
\end{tabular}
\end{adjustbox}
\end{table*}

\end{document}